\documentclass[11pt]{article}
\usepackage[final]{acl}

\usepackage{times}
\usepackage{latexsym}
\usepackage[T1]{fontenc}
\usepackage[utf8]{inputenc}
\usepackage{microtype}
\usepackage{amsmath}
\usepackage{amssymb}
\usepackage{graphicx}
\usepackage{booktabs}
\usepackage{array,colortbl}
\usepackage{xcolor}
\usepackage{multirow}
\usepackage{pifont}
\usepackage{algorithm}
\usepackage{algorithmic}
\usepackage{stfloats}
\usepackage{placeins}

\newcommand{\cmark}{\ding{51}}
\newcommand{\xmark}{\ding{55}}
\newcommand{\std}[1]{{\color{black!55}\tiny$\pm$#1}}
\newcommand{\stds}[1]{{\color{black!55}\scriptsize$\pm$#1}}

\newcommand\blfootnote[1]{%
  \begingroup
  \renewcommand\thefootnote{}\footnote{#1}%
  \addtocounter{footnote}{-1}%
  \endgroup
}

\title{IPD: Iterative-Prompt Distillation for Online Domain Adaptation}

\author{
  Yuhang Wu$^{1}$, Bo Wen$^{1}$, Shaohua Li$^{2}$, Henghua Zhang$^{3}$, Yunlong Deng$^{1}$, \\
  \textbf{Chengdong Cao$^{1}$, Long Chen$^{1}$, Kaipeng Lu$^{1}$, Yutian Chen$^{1}$, Mengze Li$^{1}$, Yunfeng Liu$^{1}$\thanks{Corresponding author.}} \\
  $^{1}$Zhuiyi Technology Co., Ltd., Shenzhen \quad $^{3}$NIO Inc. \\
  $^{2}$Institute of High Performance Computing, A*STAR
}

\begin{document}
\maketitle
\blfootnote{Code is available at \url{https://github.com/VovyH/IPD}.}

\begin{abstract}
Adapting a language model under a tight compute budget typically forces a choice between prompt optimization, which freezes weights and carries long searched instructions into every inference call, and online RL such as GRPO, which updates weights under a fixed prompt but requires costly multi-rollout exploration from binary rewards. We introduce \textbf{Iterative-Prompt Distillation (IPD)}, an online self-distillation framework that internalizes evolving textual guidance into LoRA weights and discards all guidance at deployment. At each step, the student generates one rollout under a 6-token default prompt. Whenever it errs, a frozen snapshot of the same model conditioned on an evolving textual playbook or per-query feedback runs a single greedy pass to provide verified token-level supervision via a three-term KL loss. Across seven benchmarks on Qwen3-0.6B and Qwen3.5-4B, IPD raises three-domain accuracy by 13--15\% with zero test-time prompt overhead, matches GRPO in half the time using 4.5--5.4$\times$ fewer rollouts, and matches one-round GEPA distillation at 15.9$\times$ lower cost, while aiding low-epoch SFT and surpassing GRPO at 2.8$\times$ lower cost on gold-free IFEval.
\end{abstract}

\section{Introduction}
\label{sec:intro}

\begin{figure*}[t]
    \centering
    \includegraphics[width=0.66\textwidth]{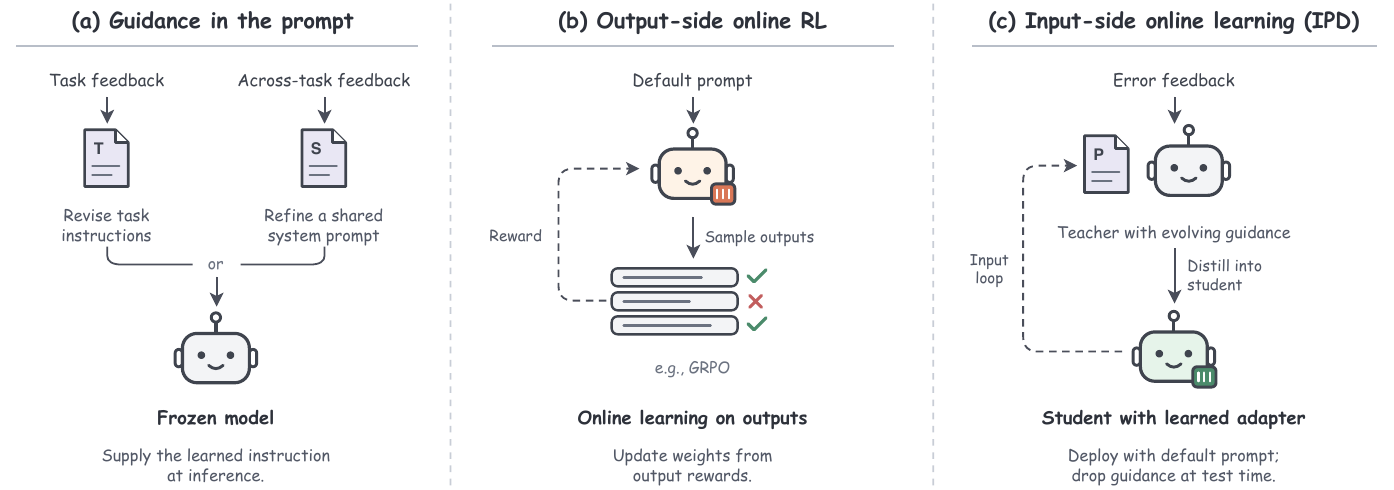}
    \caption{Comparison of three adaptation paradigms. \textbf{(a)} Prompt optimization refines instructions on a frozen model, keeping the searched prompt at inference. \textbf{(b)} Output-side online RL fixes the prompt and updates weights from outcome rewards. \textbf{(c)} IPD moves the loop to the input side, distilling evolving guidance into LoRA so deployment uses only the default prompt.}
    \label{fig:related}
\end{figure*}

Adapting a general-purpose language model to a specialized domain under a limited compute budget requires balancing held-out accuracy, training cost, and inference overhead. Existing lightweight adaptation methods generally follow two contrasting directions, illustrated in Figure~\ref{fig:related}a--b. Input-side prompt optimization~\cite{zhou2023ape,pryzant2023protegi,yuksekgonul2024textgrad,agrawal2025gepa,choi2025system}, building on in-context learning and reasoning~\cite{brown2020gpt3,wei2022cot}, uses error feedback on source tasks to rewrite system or task instructions and prepends them to every test query. While this avoids gradient updates, keeping weights frozen forces long searched rubrics into every inference call, increasing latency and token cost. Conversely, output-side online reinforcement learning (RL) such as GRPO~\cite{shao2024deepseekmath,guo2025deepseek,yu2025dapo} updates parameters under a fixed prompt using verifiable rewards, but exploring in output space typically requires sampling many rollouts per query (e.g., $G=8$) while receiving only a binary signal about whether an answer is right or wrong.

In this work, we ask whether evolving textual guidance can directly drive online parameter updates at a fraction of the rollout cost. A binary outcome reward tells the model only that its prediction failed, without indicating how to fix it. If instead we condition a frozen copy of the same model on revised textual guidance, it can often produce a verified correction in a single greedy pass. Its next-token distribution along that correction then yields dense, token-level supervision for LoRA updates~\cite{hu2021loralowrankadaptationlarge}. Because domain conventions are gradually absorbed into the adapter weights during training, all searched text can be discarded before deployment.

Building on this idea, we propose \textbf{Iterative-Prompt Distillation (IPD)}, illustrated in Figure~\ref{fig:related}c. IPD alternates between periodic validation-gated updates to a frozen teacher snapshot and a compact textual playbook $P_t = (\mathcal{R}_t, \mathcal{H}_t, \mathcal{E}_t)$---comprising shared domain rules, per-task hints, and rolling demonstrations---and online student updates. At each training step, the student draws a single rollout under the 6-token default prompt; the guided teacher runs only on student mistakes ($G \le 2$ total rollouts per query), and verified corrections are distilled into student LoRA weights through a three-term KL objective that combines forward KL on teacher fixes, reverse KL on student errors, and a base-model anchor on already-correct outputs. For heterogeneous, gold-free constraint tasks such as IFEval, an instance-level variant (\textit{IPD-Instance}) replaces the shared playbook with per-query verifier feedback while retaining the same selective sampling and distillation loop.

We evaluate IPD across seven benchmarks spanning medical QA, review analysis, logical reasoning, structured extraction, intent classification, and gold-free instruction following on Qwen3-0.6B, Qwen3.5-4B, and Llama-3.2-3B-Instruct. Across Qwen3-0.6B and Qwen3.5-4B, IPD raises three-domain accuracy by 13--15\% while deploying with only the 6-token default prompt, eliminating GEPA's 142$\times$ test-time prompt expansion. Compared to step-matched GRPO, IPD achieves comparable or higher accuracy in roughly half the wall-clock time with 4.5--5.4$\times$ fewer rollouts per step, and matches one-round GEPA distillation at 15.9$\times$ lower total cost. Controlled ablations further show that guidance granularity should match task structure---shared playbooks transfer best to unseen domain tasks, whereas per-query feedback excels on gold-free constraint following---and that IPD lowers downstream low-epoch SFT loss while outperforming GRPO at 2.8$\times$ lower cost on IFEval.

\section{Related Work}
\label{sec:related}

\paragraph{Prompt optimization.}
Automatic prompt optimization searches over natural-language instructions using training or validation feedback~\cite{zhou2023ape,pryzant2023protegi,yang2024opro,khattab2023dspy,guo2024evoprompt,wang2024promptagent}, alongside iterative self-refinement~\cite{madaan2023selfrefine,shinn2023reflexion} and soft prompting~\cite{lester2021prompttuning,li2021prefix}. Recent methods propagate textual critiques (TextGrad;~\citealp{yuksekgonul2024textgrad}), evolve rubrics from execution traces (GEPA;~\citealp{agrawal2025gepa}), or jointly optimize task and system prompts (MetaSPO;~\citealp{choi2025system}). Because weights remain frozen, the optimized prompts must be retained at inference. IPD instead treats textual guidance as transient supervision that is distilled into adapter parameters.

\paragraph{Online RL.}
Policy-gradient methods such as TRPO~\cite{schulman2015trpo}, PPO~\cite{schulman2017proximal}, RLOO~\cite{ahmadian2024rloo}, and GRPO~\cite{shao2024deepseekmath,guo2025deepseek,yu2025dapo,zheng2025group} update model weights from verifiable or human rewards~\cite{ouyang2022instructgpt}, while DPO~\cite{rafailov2023direct} learns from offline preference pairs. Rather than fixing the prompt and sampling large output groups, IPD shifts exploration to evolving textual guidance and obtains dense token-level supervision within $G \le 2$ rollouts per query.

\paragraph{On-policy self-distillation.}
Knowledge distillation matches teacher output distributions~\cite{hinton2015distill,kim2016sequence,hsieh2023distilling}, context distillation internalizes static prompts~\cite{askell2021hhh,snell2022context,padmanabhan2023propagating}, and on-policy distillation supervises along student trajectories~\cite{agarwal2024gkd,gu2024minillm,ko2024distillm}. Recent self-distillation methods condition a self-teacher on gold solutions (OPSD;~\citealp{zhao2026opsd}), demonstrations (SDFT;~\citealp{shenfeld2026sdft}), per-query error traces with reverse KL (SDPO;~\citealp{hubotter2026sdpo}), or multi-round GEPA search interleaved with distillation (SDPRO;~\citealp{park2026sdpro}). As summarized in Table~\ref{tab:axis}, IPD replaces heavy GEPA search with a handful of lightweight playbook edits (or local self-edits), runs the guided teacher only on mistakes ($G \le 2$), and combines forward KL, reverse KL, and a zero-memory base anchor into LoRA updates~\cite{hu2021loralowrankadaptationlarge,dettmers2023qlora}.

\begin{table}[t]
\centering
\resizebox{\columnwidth}{!}{%
\begingroup
\setlength{\tabcolsep}{4.0pt}
\fontsize{8.5}{10.0}\selectfont
\begin{tabular}{@{}lccccc@{}}
\toprule
\textbf{Method} & \textbf{\shortstack{Updates\\Weights}} & \textbf{\shortstack{Evolving\\Guidance}} & \textbf{\shortstack{Low Cost\\($G \le 2$)}} & \textbf{\shortstack{Token\\KL}} & \textbf{\shortstack{Default\\Test Prompt}} \\
\midrule
GEPA / MetaSPO & \xmark & \cmark & \xmark & \xmark & \xmark \\
GRPO & \cmark & \xmark & \xmark & \xmark & \cmark \\
SDFT / SDPO & \cmark & \xmark & \cmark & \cmark & \cmark \\
SDPRO & \cmark & \cmark & \xmark & \cmark & \cmark \\
\rowcolor[gray]{.93}
\textbf{IPD (Ours)} & \cmark & \cmark & \cmark & \cmark & \cmark \\
\bottomrule
\end{tabular}%
\endgroup}
\caption{Comparison of adaptation paradigms across five design axes. IPD uniquely combines parameter updates, evolving textual guidance, low-rollout ($G \le 2$) lightweight search, token-level KL supervision, and zero test-time prompt overhead.}
\label{tab:axis}
\end{table}

\section{Method}
\label{sec:method}

\begin{figure*}[t]
    \centering
    \includegraphics[width=0.98\textwidth]{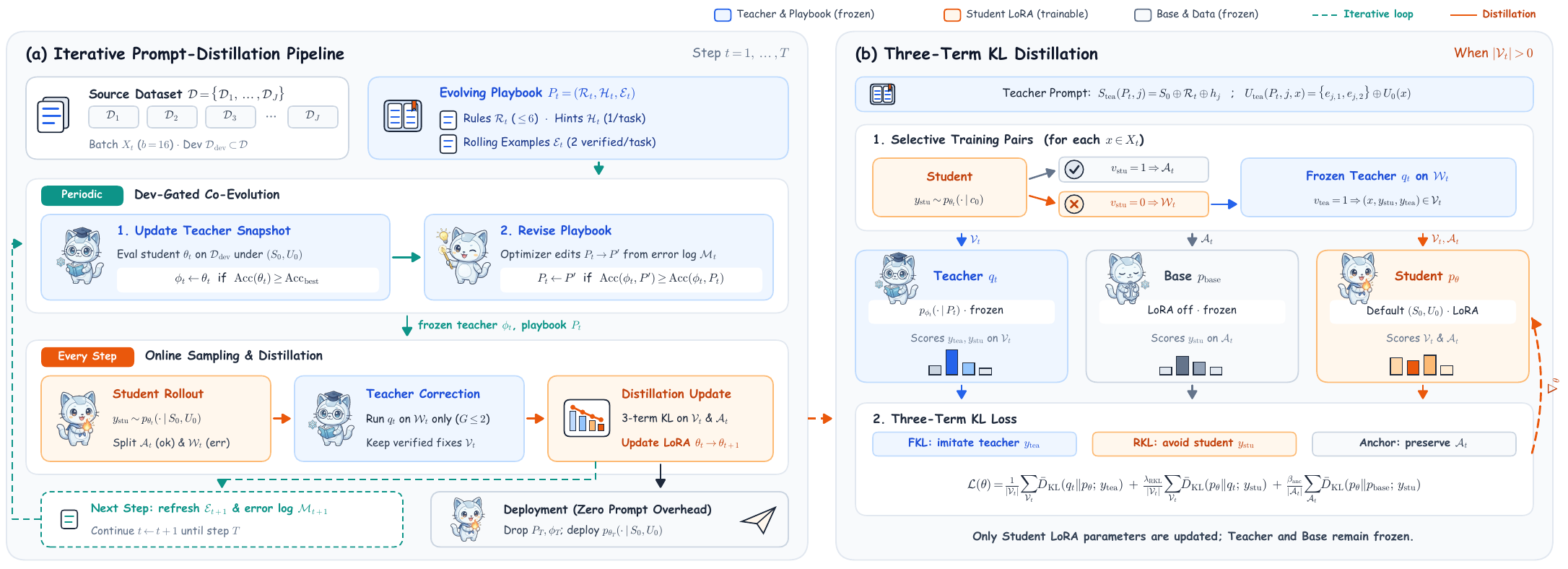}
    \caption{Overview of IPD. \textbf{(a)} At periodic checkpoints, IPD validates snapshot $\phi_t$ and playbook edits $P_t = (\mathcal{R}_t, \mathcal{H}_t, \mathcal{E}_t)$ on $\mathcal{D}_{\mathrm{dev}}$. At each step $t$, student rollouts split batch $X_t$ into correct ($\mathcal{A}_t$) and wrong ($\mathcal{W}_t$) subsets; the frozen teacher runs only on $\mathcal{W}_t$ to form verified pairs $\mathcal{V}_t$, and $P_T, \phi_T$ are discarded at deployment. \textbf{(b)} Teacher $q_t$, frozen base $p_{\mathrm{base}}$, and student $p_\theta$ score shared trajectories under $\mathcal{L}(\theta)$ to update only student LoRA.}
    \label{fig:framework}
\end{figure*}

IPD alternates between two lightweight loops (Figure~\ref{fig:framework} and Algorithm~\ref{alg:ipd}): (1) periodic validation-gated updates to a frozen teacher snapshot $\phi_t$ and a compact textual playbook $P_t$ on a fixed 16-query monitor slice $\mathcal{D}_{\mathrm{dev}} \subset \mathcal{D}$, and (2) online error-selective student--teacher sampling that distills verified corrections into student LoRA weights $\theta_t$.

\subsection{Setup and Playbook Representation}
\label{sec:setup}

Consider a vertical domain with $J = 4$ source tasks $\mathcal{D} = \{\mathcal{D}_1, \dots, \mathcal{D}_J\}$, where each query $x \in \mathcal{D}_j$ has a verifiable correctness checker returning $v \in \{0, 1\}$. At each step $t \in \{1, \dots, T\}$, we sample a balanced batch $X_t$ of $b = 16$ queries (4 per task). All models are evaluated under a fixed 6-token default system prompt $S_0$ and user template $U_0$.

\paragraph{Three views of one backbone.}
IPD shares a single frozen backbone $W_{\mathrm{base}}$ across three roles:
(i) a trainable student $p_{\theta}(\cdot \mid S_0, U_0; x)$ with rank-16 LoRA adapters $\theta_t$~\cite{hu2021loralowrankadaptationlarge} ($r_L = 16, \alpha = 32$) on all attention and MLP projections, which sees only $(S_0, U_0)$ during both training and deployment;
(ii) a frozen teacher $q_t(\cdot \mid x) \triangleq p_{\phi_t}(\cdot \mid S_{\mathrm{tea}}(P_t, j), U_{\mathrm{tea}}(P_t, j, x))$ holding a snapshot $\phi_t$ of the LoRA weights; and
(iii) the frozen base model $p_{\mathrm{base}}(\cdot \mid S_0, U_0; x)$, obtained by disabling LoRA at zero memory cost. A prompt optimizer proposes textual edits to $P_t$ from logged errors without supplying distillation logits.

\paragraph{Structured playbook.}
To keep guidance compact and transferable, IPD represents $P_t = (\mathcal{R}_t, \mathcal{H}_t, \mathcal{E}_t)$ as three components: up to six cross-task domain rules $\mathcal{R}_t$, one short task hint $h_j \in \mathcal{H}_t$ per source task, and a rolling pool $\mathcal{E}_t$ of two verified demonstrations $\{e_{j,1}, e_{j,2}\}$ per task collected online. For a query $x$ from task $j$, the teacher prompt is assembled by concatenation ($\oplus$):
\begin{equation}
\begin{aligned}
S_{\mathrm{tea}}(P_t, j) &= S_0 \oplus \mathcal{R}_t \oplus h_j, \\
U_{\mathrm{tea}}(P_t, j, x) &= \{e_{j,1}, e_{j,2}\} \oplus U_0(x).
\end{aligned}
\label{eq:prompt_assemble}
\end{equation}

\subsection{Dev-Gated Co-Evolution}
\label{sec:periodic}

As student weights $\theta_t$ absorb early formatting conventions, the remaining errors shift toward harder reasoning or domain distinctions. IPD therefore co-evolves $\phi_t$ and $P_t$ periodically rather than freezing a static prompt before training. After a greedy warm-start pass under $(S_0, U_0)$ to seed $\mathcal{E}_1$ and the error buffer $\mathcal{M}_1$, a two-stage checkpoint triggers at $t = 1$, every 10 steps, or adaptively when verified corrections drop below two for two consecutive steps (after a 5-step cooldown; ablated in Appendix Table~\ref{tab:cadence_ablation}).

Both updates are gated by greedy accuracy on $\mathcal{D}_{\mathrm{dev}}$:
{\small
\begin{equation}
\begin{aligned}
\phi_t &\leftarrow \theta_t \text{ if } \mathrm{Acc}(\theta_t) \ge \mathrm{Acc}_{\mathrm{best}}, \text{ else } \phi_{t-1}, \\
P_t &\leftarrow P' \text{ if } \mathrm{Acc}(\phi_t, P') \ge \mathrm{Acc}(\phi_t, P_t), \text{ else } P_t.
\end{aligned}
\label{eq:dev_gate}
\end{equation}
}
First, the teacher snapshot $\phi_t$ advances only if the student does not regress under $(S_0, U_0)$. Second, the prompt optimizer proposes a JSON delta $\Delta P_t$ from $\mathcal{M}_t$ to form candidate $P' = \mathrm{Apply}(P_t, \Delta P_t)$, which is accepted only if it preserves or improves teacher accuracy on $\mathcal{D}_{\mathrm{dev}}$. Between checkpoints, rules that consistently fail to help are pruned automatically (full details and meta-prompts in Appendix~\ref{app:hyper}).

\subsection{Error-Selective Three-Term Distillation}
\label{sec:distill}

\paragraph{Selective sampling ($G \le 2$).}
At step $t$, the student generates one on-policy rollout $y_{\mathrm{stu}} \sim p_{\theta_t}(\cdot \mid S_0, U_0; x)$ (temperature $1.0$) for each $x \in X_t$. The verifier partitions $X_t$ into student-correct $\mathcal{A}_t$ ($v_{\mathrm{stu}} = 1$) and student-wrong $\mathcal{W}_t$ ($v_{\mathrm{stu}} = 0$). The frozen guided teacher $q_t$ runs a single greedy pass \emph{only} on $\mathcal{W}_t$, capping total rollouts at $G \le 2$ per query. Keeping only verified teacher fixes yields
\begin{equation}
\mathcal{V}_t = \big\{(x, y_{\mathrm{stu}}, y_{\mathrm{tea}}) : v_{\mathrm{stu}} = 0,\; v_{\mathrm{tea}} = 1\big\}.
\label{eq:verified_set}
\end{equation}

\paragraph{Three-term KL objective.}
Because $p_\theta$, $p_{\mathrm{base}}$, and $q_t$ share a backbone and vocabulary $\mathcal{V}_{\mathrm{tok}}$, we measure answer-token mean KL across asymmetric contexts---default $c_0 = (S_0, U_0)$ versus guided $c_t = (S_{\mathrm{tea}}, U_{\mathrm{tea}})$---along any shared trajectory $y = (y_1, \dots, y_{|y|})$:
{\small
\begin{equation}
\begin{aligned}
\overline{D}_{\mathrm{KL}}(p \| q;\, y) &= \frac{1}{|y|}\sum_{\tau=1}^{|y|} D_{\mathrm{KL}}\!\big(p(\cdot \mid c_p, y_{<\tau}) \\
&\qquad\qquad\qquad \|\; q(\cdot \mid c_q, y_{<\tau})\big).
\end{aligned}
\label{eq:token_kl}
\end{equation}
}
Whenever $|\mathcal{V}_t| > 0$, we update only student LoRA $\theta$ via
\begin{equation}
\begin{aligned}
\mathcal{L}(\theta) &= \frac{1}{|\mathcal{V}_t|}\sum_{\mathcal{V}_t}\overline{D}_{\mathrm{KL}}\!\big(q_t \,\|\, p_\theta;\, y_{\mathrm{tea}}\big) \\
&\quad + \frac{\lambda_{\mathrm{RKL}}}{|\mathcal{V}_t|}\sum_{\mathcal{V}_t}\overline{D}_{\mathrm{KL}}\!\big(p_\theta \,\|\, q_t;\, y_{\mathrm{stu}}\big) \\
&\quad + \frac{\beta_{\mathrm{anc}}}{|\mathcal{A}_t|}\sum_{\mathcal{A}_t}\overline{D}_{\mathrm{KL}}\!\big(p_\theta \,\|\, p_{\mathrm{base}};\, y_{\mathrm{stu}}\big).
\end{aligned}
\label{eq:loss}
\end{equation}
As depicted in Figure~\ref{fig:framework}b, Eq.~\eqref{eq:loss} combines forward KL on verified teacher fixes $y_{\mathrm{tea}}$ (mode-covering imitation), on-policy reverse KL on student errors $y_{\mathrm{stu}}$ ($\lambda_{\mathrm{RKL}} = 0.25$) to suppress erroneous tokens, and a base-model anchor on $\mathcal{A}_t$ ($\beta_{\mathrm{anc}} = 0.04$, omitted if $|\mathcal{A}_t|=0$) to prevent drift. After each AdamW update, verified outputs refresh the FIFO pool $\mathcal{E}_{t+1}$ and unresolved errors enter $\mathcal{M}_{t+1}$. Once training finishes, $P_T$ and $\phi_T$ are discarded, and $p_{\theta_T}(\cdot \mid S_0, U_0)$ is deployed directly.

\paragraph{Instance-level guidance for gold-free tasks.}
While shared playbooks capture recurring domain conventions, heterogeneous gold-free tasks such as IFEval impose arbitrary per-query formatting constraints. Our \textit{IPD-Instance} variant retains the exact same $\phi_t$ dev gate, selective $G \le 2$ sampling, and Eq.~\eqref{eq:loss}, but replaces $U_{\mathrm{tea}}$ on $\mathcal{W}_t$ with a per-query prompt containing $y_{\mathrm{stu}}$ and the verifier's violated constraint IDs (templates in Appendix~\ref{app:hyper}).

\begin{algorithm}[t]
\caption{Iterative-Prompt Distillation (IPD)}
\label{alg:ipd}
{\small
\begin{algorithmic}[1]
\REQUIRE Source $\mathcal{D} = \{\mathcal{D}_1, \dots, \mathcal{D}_J\}$, dev slice $\mathcal{D}_{\mathrm{dev}} \subset \mathcal{D}$, default prompt $(S_0, U_0)$, steps $T$
\STATE Initialize $\theta_1$, $\phi_0 \leftarrow \theta_1$, and playbook $P_1 = (\mathcal{R}_1, \mathcal{H}_1, \mathcal{E}_1)$ via warm-start pass
\FOR{$t = 1, \dots, T$}
  \IF{periodic update triggered}
    \STATE Evaluate on $\mathcal{D}_{\mathrm{dev}}$; update $\phi_t$ and $P_t$ via Eq.~\eqref{eq:dev_gate}
  \ELSE
    \STATE $\phi_t \leftarrow \phi_{t-1}$
  \ENDIF
  \STATE Sample batch $X_t = \{x_1, \dots, x_b\} \subset \mathcal{D}$
  \STATE Roll out $y_{\mathrm{stu}} \sim p_{\theta_t}(\cdot \mid S_0, U_0; x)$; split into $\mathcal{A}_t, \mathcal{W}_t$
  \STATE Run frozen teacher $q_t \triangleq p_{\phi_t}(\cdot \mid P_t)$ on $\mathcal{W}_t$ only; collect $\mathcal{V}_t$ by Eq.~\eqref{eq:verified_set}
  \IF{$|\mathcal{V}_t| > 0$}
    \STATE Update student LoRA $\theta_t \to \theta_{t+1}$ via $\nabla_\theta \mathcal{L}(\theta)$ in Eq.~\eqref{eq:loss}
  \ENDIF
  \STATE Refresh $\mathcal{E}_{t+1}$, rule stats $(c_k^+, c_k^-)$, and error buffer $\mathcal{M}_{t+1}$
\ENDFOR
\RETURN Deployed student $p_{\theta_T}(\cdot \mid S_0, U_0)$
\end{algorithmic}
}
\end{algorithm}

\section{Experiments}
\label{sec:experiment}

\subsection{Experimental Settings}
\label{sec:settings}

\paragraph{Domains and benchmarks.}
Each primary domain trains on four labeled source tasks (50 examples each, 200 total) and evaluates strictly on unseen held-out targets under $(S_0, U_0)$. We evaluate Medical QA across four held-out MedMCQA specialties~\cite{pal2022medmcqa}, Review Analysis across three Amazon categories~\cite{ni2019amazon}, and Reasoning across three BIG-Bench tasks~\cite{srivastava2023bigbench}. On Qwen3.5-4B, we further evaluate entity extraction on CrossNER~\cite{liu2021crossner} with CoNLL-2003~\cite{tjong2003conll}, intent classification on BANKING77~\cite{casanueva2020banking77}, relation extraction on InstructUIE-RE~\cite{wang2023instructuie}, and gold-free instruction following on IFEval~\cite{zhou2023ifeval}. Full dataset splits are listed in Appendix~\ref{app:datasets}.

\paragraph{Label access and leakage control.}
On labeled benchmarks, the prompt optimizer reads only source-task error logs (question, student prediction, and gold label), matching MetaSPO, GEPA, and TextGrad. It generates textual edits in 7--8 calls (or zero external calls locally) without supplying distillation logits; API costs appear in Appendix Table~\ref{tab:api_cost}. We also include strictly disjoint 32-query dev splits and a \textit{No-Gold IPD} control that removes all gold labels from optimizer logs, alongside strictly gold-free IFEval. Held-out test targets remain completely unseen until final evaluation under $(S_0, U_0)$.

\paragraph{Models and baselines.}
Our primary experiments use Qwen3-0.6B-Base~\cite{yang:25qwen3} across seeds 42--44 with either a local Qwen3-8B optimizer or external DeepSeek-v4-flash and GPT-6.1 optimizers, and scale to Qwen3.5-4B~\cite{qwen35:25repo} and Meta Llama-3.2-3B-Instruct. IPD and GRPO share identical ordered 16-query batches $X_t$, rank-16 LoRA adapters, AdamW ($\text{lr}=5 \times 10^{-6}$), and matched step horizons. Baselines include black-box prompt optimization with MetaSPO~\cite{choi2025system} and GEPA~\cite{agrawal2025gepa}, white-box GRPO~\cite{shao2024deepseekmath} ($G=8$ and $G=4$), one-round GEPA distillation, and offline rejection-sampling SFT; full hyperparameters appear in Appendix~\ref{app:hyper} and \ref{app:perseed}.

\begin{table*}[t]
\centering
\resizebox{\textwidth}{!}{%
\begingroup
\setlength{\tabcolsep}{3.0pt}
\fontsize{8.5}{10.2}\selectfont
\begin{tabular}{@{}l*{10}{c}cc@{}}
\toprule
\multirow{2}{*}[-2pt]{\textbf{Method}} & \multicolumn{4}{c}{\textbf{Medical}} & \multicolumn{3}{c}{\textbf{Review}} & \multicolumn{3}{c}{\textbf{Reasoning}} & \multirow{2}{*}[-2pt]{\textbf{Avg.}} & \multirow{2}{*}[-2pt]{\textbf{Time}} \\
\cmidrule(lr){2-5}\cmidrule(lr){6-8}\cmidrule(lr){9-11}
& \textbf{Ana.} & \textbf{Ped.} & \textbf{Den.} & \textbf{Sur.} & \textbf{Elec.} & \textbf{Pet} & \textbf{Sprt.} & \textbf{Cnt.} & \textbf{Col.} & \textbf{Epi.} & & \\
\midrule
\multicolumn{13}{@{}l}{\textit{Black-box (frozen weights, searched prompt kept at test time)}} \\
\hspace{0.4em}Default & 36.8 & 28.2 & 31.6 & 29.3 & 40.9 & 36.0 & 32.4 & 32.0 & 48.5 & 56.0 & 37.80 & -- \\
\hspace{0.4em}MetaSPO & 36.3\std{2.2} & \textbf{30.5}\std{0.7} & 34.5\std{3.6} & 30.4\std{0.9} & 48.1\std{12.4} & 41.4\std{9.4} & 40.4\std{13.9} & \textbf{37.5}\std{1.8} & 44.2\std{5.9} & 45.5\std{1.1} & 39.54\std{4.56} & $\sim$79.8m \\
\hspace{0.4em}GEPA & 37.3\std{3.3} & 28.8\std{1.4} & 34.7\std{1.2} & 28.5\std{0.7} & 76.9\std{3.5} & 66.5\std{2.1} & 70.3\std{3.1} & 32.7\std{2.0} & 45.2\std{1.6} & 45.2\std{2.0} & 48.19\std{1.36} & $\sim$117.6m \\
\midrule
\multicolumn{13}{@{}l}{\textit{White-box (LoRA updated, evaluated under 6-token default prompt alone)}} \\
\hspace{0.4em}GRPO ($G=8$) & 36.5\std{0.9} & 27.2\std{1.6} & \textbf{35.4}\std{2.4} & 30.0\std{1.0} & 76.3\std{1.3} & 69.1\std{0.3} & 74.5\std{1.2} & 32.0\std{0.5} & \textbf{48.8}\std{0.8} & \textbf{56.5}\std{0.9} & 50.45\std{0.53} & 18.1m \\
\hspace{0.4em}GRPO ($G=4$)$^\dagger$ & 34.6 & 26.5 & 32.6 & 32.0 & 76.8 & 69.8 & 74.4 & 32.0 & 48.8 & 57.3 & 50.36 & 16.7m \\
\rowcolor[gray]{.93}
\hspace{0.4em}IPD (Qwen3-8B) & \textbf{37.9}\std{1.3} & 28.2\std{0.9} & 34.6\std{1.0} & 30.1\std{0.5} & 72.5\std{4.6} & 65.9\std{5.3} & 69.2\std{5.9} & 34.0\std{1.0} & 48.5\std{0.5} & 55.9\std{0.4} & 49.33\std{1.67} & 10.5m \\
\rowcolor[gray]{.93}
\hspace{0.4em}IPD (DeepSeek) & 37.2\std{0.7} & 28.1\std{1.0} & 33.9\std{2.9} & \textbf{30.4}\std{0.6} & \textbf{77.3}\std{0.3} & \textbf{70.2}\std{0.5} & \textbf{74.9}\std{0.9} & 33.2\std{0.8} & 48.0\std{0.2} & 55.9\std{0.3} & \textbf{50.74}\std{0.28} & \textbf{8.5m} \\
\bottomrule
\end{tabular}%
\endgroup}
\caption{Three-seed (42--44) held-out accuracy across 10 targets on Qwen3-0.6B (mean$\pm$std, \%). \textbf{Avg.} is the three-domain macro-average and \textbf{Time} is mean training minutes ($^\dagger$seed 42 only; full per-seed splits in Appendix Tables~\ref{tab:perseed} and \ref{tab:timing_breakdown}). Best 3-seed mean per column in \textbf{bold}.}
\label{tab:main_06b}
\end{table*}

\subsection{Main Results}
\label{sec:exp_main}

\begin{figure*}[t]
    \centering
    \includegraphics[width=0.62\textwidth]{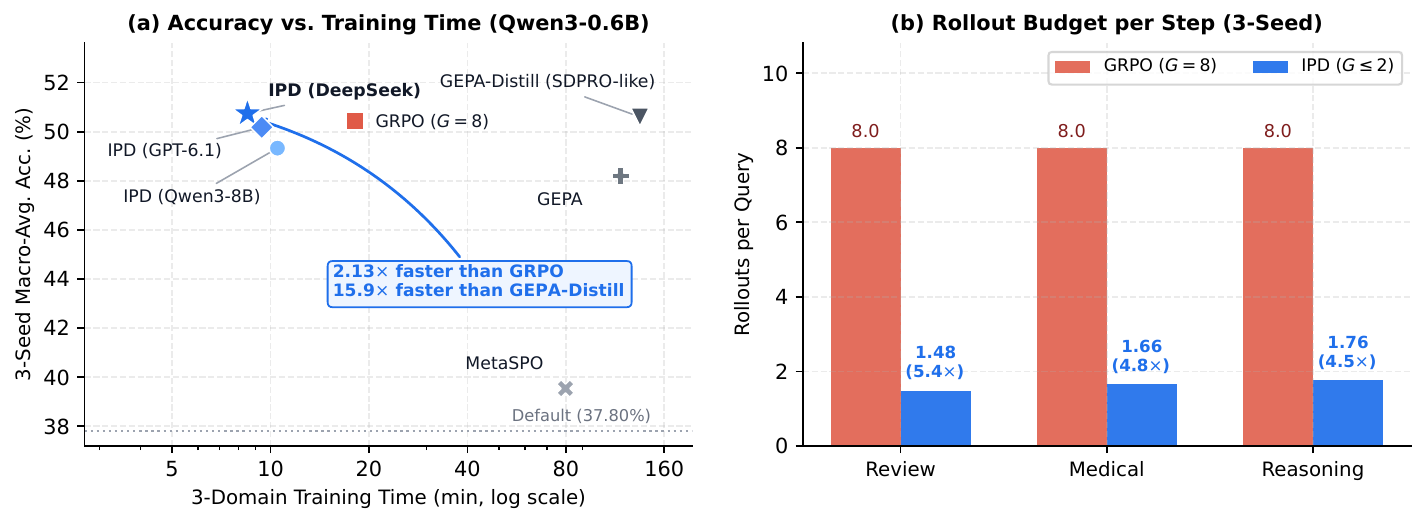}
    \caption{Three-seed accuracy vs.\ training time and rollout efficiency on Qwen3-0.6B. \textbf{(a)} IPD (DeepSeek) matches GRPO at $2.13\times$ lower cost and GEPA-Distill at $15.9\times$ lower cost. \textbf{(b)} Selective execution bounds rollouts to $G \le 2$ (4.5--5.4$\times$ fewer).}
    \label{fig:pareto}
\end{figure*}

Table~\ref{tab:main_06b} reports three-seed held-out accuracy across all 10 targets on Qwen3-0.6B, and Figure~\ref{fig:pareto} plots accuracy against training time and rollout cost.

IPD with DeepSeek raises the three-domain average from 37.80\% to $50.74 \pm 0.28\%$ (+12.94\%), outperforming both MetaSPO (39.54\%) and GEPA (48.19\%) while deploying under the 6-token default prompt alone. Discarding all searched text after training eliminates GEPA's 142$\times$ test-time prompt expansion (854 vs.\ 6 tokens; Appendix Table~\ref{tab:gepa_overhead}). Even with a local Qwen3-8B optimizer and zero external API calls, IPD reaches $49.33 \pm 1.67\%$ in 10.5 minutes (7.6--11.2$\times$ faster than MetaSPO and GEPA).

Relative to step-matched GRPO ($50.45 \pm 0.53\%$ in 18.1 minutes), IPD reaches slightly higher accuracy in 2.13$\times$ less wall-clock time while using 4.5--5.4$\times$ fewer rollouts per step (Figure~\ref{fig:pareto}b). On this 0.6B base model, gains concentrate largely on Review Analysis via output-format alignment, while Medical and Reasoning are bottlenecked by small-model self-teacher capacity; Section~\ref{sec:exp_scale} shows that scaling to 4B unlocks clear non-formatting transfer.

\subsection{Optimizers, SDPRO Efficiency, and Downstream SFT}
\label{sec:exp_opt}

Table~\ref{tab:opt_ablation} compares three IPD prompt optimizers against GRPO and a one-round \textit{GEPA-Distill} baseline (an SDPRO-like control that distills GEPA's 854-token prompts under the same three-term KL loop). All three IPD optimizers finish within 10.5 minutes, with DeepSeek reaching 50.74\% at roughly half the seed variance of GRPO. Although \textit{GEPA-Distill} removes inference prompt overhead and reaches 50.60\%, its upstream search and long-prompt distillation take 134.8 minutes; IPD matches it at 15.9$\times$ lower total cost and twice the speed of GEPA's distillation stage alone.

\begin{table}[t]
\centering
\resizebox{\columnwidth}{!}{%
\begingroup
\setlength{\tabcolsep}{3.4pt}
\fontsize{8.3}{9.8}\selectfont
\begin{tabular}{@{}lccccc@{}}
\toprule
\textbf{Method} & \textbf{Med.} & \textbf{Rev.} & \textbf{Reas.} & \textbf{Avg.} & \textbf{Time} \\
\midrule
GRPO & 32.27\std{0.95} & 73.29\std{0.80} & 45.78\std{0.21} & 50.45\std{0.53} & 18.1m \\
GEPA-Distill & 31.95 & \textbf{74.31} & 45.53 & 50.60\std{0.53} & 134.8m \\
\midrule
IPD (Qwen3-8B) & \textbf{32.69}\std{0.68} & 69.18\std{5.24} & 46.14\std{0.29} & 49.33\std{1.67} & 10.5m \\
IPD (GPT-6.1) & 31.45\std{1.29} & 72.78\std{1.04} & \textbf{46.30}\std{0.46} & 50.18\std{0.86} & 9.4m \\
\rowcolor[gray]{.93}
IPD (DeepSeek) & 32.40\std{1.06} & 74.13\std{0.47} & 45.69\std{0.27} & \textbf{50.74}\std{0.28} & \textbf{8.5m} \\
\bottomrule
\end{tabular}%
\endgroup}
\caption{Three-seed (42--44) optimizer and GEPA-Distill comparison on Qwen3-0.6B (mean$\pm$std, \%; GRPO uses $G=8$, Qwen3-8B is local). Offline RS-SFT and disjoint/No-Gold controls appear in Appendix Table~\ref{tab:perseed_fair}.}
\label{tab:opt_ablation}
\end{table}

\begin{figure*}[t]
    \centering
    \includegraphics[width=0.27\textwidth]{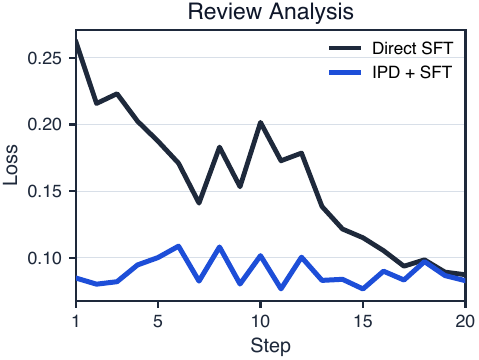}\hfill
    \includegraphics[width=0.27\textwidth]{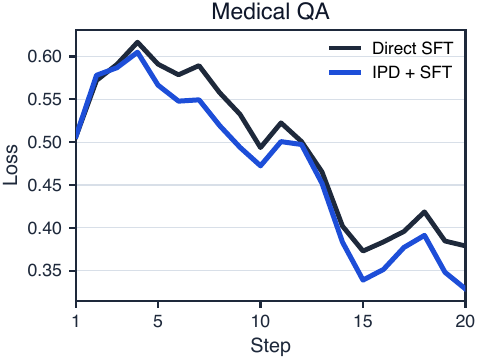}\hfill
    \includegraphics[width=0.27\textwidth]{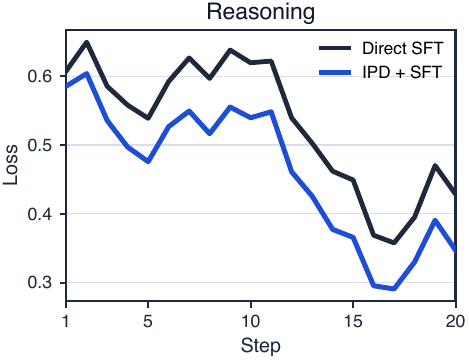}
    \caption{20-step downstream supervised LoRA cross-entropy loss on Qwen3-0.6B: initializing from IPD consistently lowers optimization loss relative to Direct SFT across all three domains on identical source batches.}
    \label{fig:domain_loss}
\end{figure*}

At a matched 8-call API budget, IPD beats offline DeepSeek RS-SFT (50.74\% vs.\ 50.14\%), whereas 10$\times$ RS-SFT reaches 51.41\% when abundant teacher outputs are available; disjoint 32-query dev and No-Gold controls (Appendix Table~\ref{tab:perseed_fair}) confirm that stripping gold labels matches labeled logs on seed 42 (49.98\% vs.\ 49.79\%). Continuing from a local IPD checkpoint for 20 LoRA SFT steps also lowers cross-entropy across all three domains compared to Direct SFT (0.3313 vs.\ 0.3795; Figure~\ref{fig:domain_loss}), lifting accuracy from 50.30\% to 50.76\% (Appendix~\ref{app:sft}).

\subsection{Scaling to Qwen3.5-4B}
\label{sec:exp_scale}

\begin{table}[t]
\centering
\resizebox{\columnwidth}{!}{%
\begingroup
\setlength{\tabcolsep}{4.2pt}
\fontsize{8.5}{10.0}\selectfont
\begin{tabular}{@{}lcccccc@{}}
\toprule
\textbf{Method} & \textbf{Med.} & \textbf{Rev.} & \textbf{Reas.} & \textbf{Avg.} & \textbf{$\Delta$} & \textbf{Time} \\
\midrule
Default & 50.60 & 39.27 & \textbf{91.58} & 60.48 & -- & -- \\
GRPO & \textbf{60.15} & \textbf{81.53} & 88.33 & \textbf{76.67} & $+16.19$ & 86.8m \\
\rowcolor[gray]{.93}
IPD (DeepSeek) & 59.28 & 75.27 & 90.92 & 75.16 & $+14.68$ & \textbf{47.8m} \\
\bottomrule
\end{tabular}%
\endgroup}
\caption{Three-domain scaling on Qwen3.5-4B (\%) and training time (seed 42; GRPO uses $G=8$; $\Delta$ vs.\ Default; timing breakdown in Appendix Table~\ref{tab:timing_breakdown}).}
\label{tab:main_4b}
\end{table}

Table~\ref{tab:main_4b} scales IPD to Qwen3.5-4B under the same schedule using 11 API calls. IPD improves overall accuracy by 14.68\% in 47.8 minutes, approaching GRPO at 1.82$\times$ lower wall-clock cost while better preserving Reasoning accuracy (90.92\% vs.\ 88.33\%). At 4B scale, concise Medical QA rules translate into an 8.68\% gain on unseen specialties, confirming genuine non-formatting domain transfer.

\paragraph{Unified multi-benchmark adaptation and SFT.}
Table~\ref{tab:multibench_sft} evaluates joint online adaptation across CrossNER, BANKING77, and InstructUIE-RE over three seeds. Online IPD alone lifts InstructUIE-RE by 2.94\% F1 while retaining 91.50\% on untouched BIG-Bench reasoning, indicating minimal forgetting. When paired with 1-epoch SFT, IPD+SFT outperforms Direct SFT on all three benchmarks, lowers supervised cross-entropy on every seed (0.2201 vs.\ 0.2282), and reduces seed variance by 34\%; running IPD after 1-epoch SFT reaches 54.75\%. Over 2--3 offline epochs, Direct SFT climbs to 57.41--58.27\% and overtakes IPD+SFT (Appendix Table~\ref{tab:sft_loss}), consistent with IPD's role as an online adapter and low-epoch warm start.

\begin{table}[t]
\centering
\resizebox{\columnwidth}{!}{%
\begingroup
\setlength{\tabcolsep}{3.2pt}
\fontsize{8.2}{9.7}\selectfont
\begin{tabular}{@{}lccccc@{}}
\toprule
\textbf{Method} & \textbf{CrossNER} & \textbf{BANKING77} & \textbf{InstructUIE} & \textbf{Avg.} & \textbf{Ret.} \\
\midrule
Default & 44.21 & 69.00 & 13.03 & 42.08 & 91.58 \\
IPD (online) & 45.87\std{3.70} & 69.20\std{0.00} & 15.97\std{0.39} & 43.68\std{1.19} & 91.50 \\
\midrule
Direct SFT & 56.47\std{4.94} & 76.40\std{0.72} & 28.37\std{1.74} & 53.75\std{2.18} & 91.58 \\
\rowcolor[gray]{.93}
IPD + SFT & 57.05\std{4.05} & \textbf{76.73}\std{0.31} & \textbf{29.71}\std{1.09} & 54.50\std{1.44} & -- \\
SFT + IPD & \textbf{58.20}\std{3.65} & 76.47\std{1.27} & 29.59\std{1.58} & \textbf{54.75}\std{1.91} & -- \\
\bottomrule
\end{tabular}%
\endgroup}
\caption{Three-seed (42--44) unified adaptation ($T=50$) and 1-epoch SFT on Qwen3.5-4B (mean$\pm$std, \%). \textbf{Ret.} is untouched BIG-Bench reasoning accuracy (1,000 queries); 2--3 epoch SFT controls appear in Appendix Table~\ref{tab:sft_loss}.}
\label{tab:multibench_sft}
\end{table}

\paragraph{Gold-free instruction following.}
Table~\ref{tab:ifeval} evaluates a strictly gold-free, zero-API setting where offline SFT cannot be applied. Models train on 240 zero-leakage synthetic multi-constraint prompts verified by official IFEval checkers~\cite{zhou2023ifeval} and are evaluated under $(S_0, U_0)$ on all 541 official test prompts.

\begin{table}[t]
\centering
\resizebox{\columnwidth}{!}{%
\begingroup
\setlength{\tabcolsep}{4.0pt}
\fontsize{8.3}{9.8}\selectfont
\begin{tabular}{@{}lcccc@{}}
\toprule
\textbf{Method} & \textbf{Roll.} & \textbf{Prompt (\%)} & \textbf{Inst.\ (\%)} & \textbf{Time} \\
\midrule
\multicolumn{5}{@{}l}{\textit{Qwen3.5-4B (3-Seed; 541 Prompts / 834 Constraints)}} \\
Default & -- & 80.22 & 85.37 & -- \\
\textit{Ref: Qwen3.5-9B (2.25$\times$)} & -- & \textit{82.99} & \textit{87.65} & -- \\
Vanilla SDPO & 1.0 & 81.58\stds{0.75} & 86.61\stds{0.73} & \textbf{8.1m} \\
Matched SDPO & 1.0 & 81.45\stds{0.83} & 86.77\stds{0.72} & 22.1m \\
GRPO & 8.0 & 81.82\stds{0.91} & 86.81\stds{0.43} & 41.6m \\
\rowcolor[gray]{.93}
IPD-Instance & $\le$2 & \textbf{82.81}\stds{1.03} & \textbf{87.69}\stds{0.60} & 15.0m \\
\hspace{0.5em}w/o Base Anchor$^\dagger$ & $\le$2 & 80.04 & 85.73 & 14.8m \\
\hspace{0.5em}w/o Reverse KL$^\dagger$ & $\le$2 & 82.44 & 87.05 & 16.0m \\
IPD-Playbook$^\dagger$ & $\le$2 & 80.96 & 86.57 & 15.9m \\
\midrule
\multicolumn{5}{@{}l}{\textit{Meta Llama-3.2-3B-Instruct (3-Seed)}} \\
Default & -- & 71.53 & 79.38 & -- \\
Vanilla SDPO & 1.0 & 69.81\stds{0.83} & 78.70\stds{0.92} & \textbf{10.0m} \\
\rowcolor[gray]{.93}
IPD-Instance & $\le$2 & \textbf{71.10}\stds{0.75} & \textbf{79.14}\stds{0.67} & 20.4m \\
\bottomrule
\end{tabular}%
\endgroup}
\caption{Gold-free IFEval under one unified checker (zero API, $T=30$; Matched SDPO uses $T=60$ with JSD+Anchor; $^\dagger$seed 42 vs.\ 83.73/88.25\% full \textit{IPD-Instance}). Full per-seed scores and bootstrap CIs appear in Appendix Table~\ref{tab:ifeval_perseed}.}
\label{tab:ifeval}
\end{table}

On Qwen3.5-4B, \textit{IPD-Instance} improves prompt-strict accuracy by 2.59\% and instruction-strict accuracy by 2.32\% ($p = 0.012$ and $0.0004$ under prompt-level cluster bootstrap). It surpasses GRPO at 2.77$\times$ lower wall-clock cost ($p = 0.042$ on instruction-strict accuracy), comes within 0.2\% of the 2.25$\times$ larger Qwen3.5-9B model, and outperforms both \textit{Vanilla SDPO} and \textit{Matched SDPO} on all three seeds (though differences over SDPO are not significant at $p < 0.05$). Removing Base Anchor or Reverse KL noticeably degrades performance, while global rules alone (\textit{IPD-Playbook}) underperform and \textit{IPD-Hybrid} rejects all global edits (Appendix Table~\ref{tab:ifeval_perseed}). On Llama-3.2-3B-Instruct, unanchored \textit{Vanilla SDPO} drops below Default on every seed, whereas \textit{IPD-Instance} outperforms SDPO on all three seeds while remaining bounded by 3B self-correction capacity.

\begin{figure*}[t]
    \centering
    \includegraphics[width=0.75\textwidth]{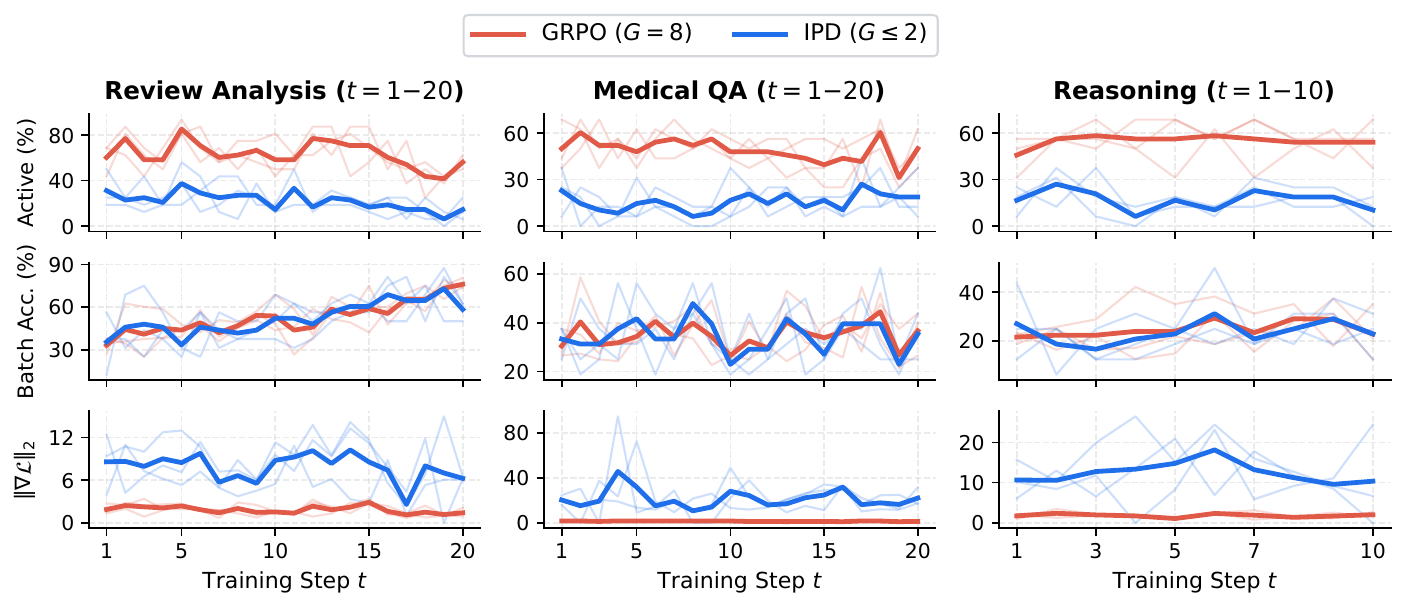}
    \caption{Three-seed training dynamics on Qwen3-0.6B ($n=3$; bold: mean, faint: seeds). IPD updates on 15--30\% of queries (top) with $G \le 2$ rollouts yet matches GRPO batch accuracy (middle) via stronger gradients (bottom).}
    \label{fig:taylor}
\end{figure*}

\subsection{Mechanism Controls and Ablations}
\label{sec:exp_ablation}

Table~\ref{tab:ablation_crossner} isolates the contributions of guidance structure, optimizer strength, and KL supervision on CrossNER ($T=60$). Under the zero-API three-seed controls, per-query error traces fit CoNLL-2003 formatting well but lag on unseen CrossNER-AI, whereas co-evolving a shared playbook with Qwen3.5-4B as its own optimizer wins CrossNER-AI on all three seeds (+3.68\% F1 over \textit{SDPO-like}). Together with Table~\ref{tab:ifeval}, these results show that guidance granularity should match task structure: shared playbooks transfer best to unseen domain tasks, whereas per-query feedback suits heterogeneous constraint following.

\begin{table}[t]
\centering
\resizebox{\columnwidth}{!}{%
\begingroup
\setlength{\tabcolsep}{4.0pt}
\fontsize{8.3}{9.7}\selectfont
\begin{tabular}{@{}lcccc@{}}
\toprule
\textbf{Method} & \textbf{AI} & \textbf{CoNLL} & \textbf{Avg.} & \textbf{Time} \\
\midrule
Default & 28.77 & 59.64 & 44.21 & -- \\
\midrule
\multicolumn{5}{@{}l}{\textit{Zero-API Controls (3-Seed, Local Self-Optimization)}} \\
SDFT-like (examples only) & 38.33\stds{1.02} & 62.20\stds{1.92} & 50.26\stds{0.79} & 15.0m \\
SDPO-like (error trace) & 35.69\stds{0.87} & \textbf{64.90}\stds{1.27} & 50.29\stds{0.77} & \textbf{14.3m} \\
\rowcolor[gray]{.93}
IPD (self-optimized) & \textbf{39.37}\stds{1.43} & 62.90\stds{0.86} & \textbf{51.13}\stds{1.04} & 18.9m \\
\midrule
\multicolumn{5}{@{}l}{\textit{External Optimizer Controls (DeepSeek, Seed 42)}} \\
Static initial playbook & 38.23 & \textbf{65.19} & 51.71 & 13.0m \\
Static final playbook & 42.61 & 65.09 & 53.85 & \textbf{12.0m} \\
Hard-label SFT & 45.16 & 64.15 & 54.65 & 12.3m \\
\rowcolor[gray]{.93}
IPD (60 steps) & 47.27 & 64.80 & 56.03 & 14.7m \\
\rowcolor[gray]{.93}
IPD (100 steps) & \textbf{49.51} & 64.86 & \textbf{57.19} & 29.9m \\
\bottomrule
\end{tabular}%
\endgroup}
\caption{Zero-API 3-seed (top) and DeepSeek scaling controls (bottom) on CrossNER (Qwen3.5-4B, $T=60$ unless noted, entity F1 \%; step/shot sweeps and hindsight oracle at 58.52\% in Appendix Table~\ref{tab:crossner_controls}).}
\label{tab:ablation_crossner}
\end{table}

\begin{table}[t]
\centering
\resizebox{\columnwidth}{!}{%
\begingroup
\setlength{\tabcolsep}{3.8pt}
\fontsize{8.3}{9.7}\selectfont
\begin{tabular}{@{}lccccc@{}}
\toprule
\textbf{Variant} & \textbf{Med.} & \textbf{Rev.} & \textbf{Reas.} & \textbf{Avg.} & \textbf{Time} \\
\midrule
\multicolumn{6}{@{}l}{\textit{Loss Ablation ($T=40$, Seed 42)}} \\
\rowcolor[gray]{.93}
IPD & 32.08 & 72.07 & 46.00 & 50.05 & \textbf{14.5m} \\
w/o Reverse KL & 29.39 & 72.00 & \textbf{46.67} & 49.35 & 17.0m \\
w/o Base Anchor & 31.72 & 71.67 & 45.83 & 49.74 & 15.6m \\
w/o Dev-gate & \textbf{32.89} & \textbf{72.53} & \textbf{46.67} & \textbf{50.70} & 16.8m \\
\midrule
\multicolumn{6}{@{}l}{\textit{Dev-Gate Stability (3-Seed Mean)}} \\
\rowcolor[gray]{.93}
IPD & \textbf{32.69} & \textbf{69.18} & \textbf{46.14} & \textbf{49.33}\stds{1.67} & 10.5m \\
w/o Dev-gate & 32.15 & 66.56 & 45.78 & 48.16\stds{4.02} & \textbf{9.1m} \\
\bottomrule
\end{tabular}%
\endgroup}
\caption{Component ablation on Qwen3-0.6B with local Qwen3-8B optimizer (\%). Removing Dev-gate accepts a bad edit on seed 43, dropping Review by 10.20\% and raising std $2.4\times$.}
\label{tab:component_ablation}
\end{table}

With DeepSeek as optimizer, the static final playbook ($P_{60}$) improves CrossNER-AI by 4.38\% F1 over the initial playbook ($P_1$), replaying oracle rules with updating snapshots reaches 58.52\% (Appendix Table~\ref{tab:crossner_controls}), and replacing soft KL with hard-label SFT drops 1.38\% F1. On Qwen3-0.6B (Table~\ref{tab:component_ablation}), removing Reverse KL lowers Medical QA by 2.69\% and removing Base Anchor hurts every domain; while disabling Dev-gate can fluctuate higher on one seed, it lowers the 3-seed mean and raises std by 2.4$\times$ due to a corrupted step-1 edit on seed 43.

\section{Mechanism Analysis}
\label{sec:analysis}

To understand why input-side distillation yields better update directions under a small rollout budget, let $\mathcal{B}$ be a fixed held-out gold probe (four unseen examples per task) shared by IPD and GRPO, with token-mean log-likelihood $\mathcal{J}_{\mathcal{B}}(\theta) \triangleq -\mathrm{CE}_{\mathcal{B}}(\theta)$. For each post-clip AdamW step $\Delta\theta_t = \theta_{t+1} - \theta_t$, the exact probe change decomposes as
\begin{equation}
\Delta\mathcal{J}_{\mathcal{B}}(\theta_t) =
\underbrace{\langle \nabla_\theta \mathcal{J}_{\mathcal{B}}(\theta_t),\, \Delta\theta_t \rangle}_{T_1\;\text{(first-order alignment)}} + R_2(\Delta\theta_t),
\label{eq:taylor}
\end{equation}
where $T_1$ captures first-order alignment with the held-out gold gradient and $R_2 = \Delta\mathcal{J}_{\mathcal{B}} - T_1$ is the higher-order remainder.

\begin{table}[t]
\centering
\resizebox{\columnwidth}{!}{%
\begingroup
\setlength{\tabcolsep}{4.6pt}
\fontsize{8.4}{9.9}\selectfont
\begin{tabular}{@{}lcccc@{}}
\toprule
\textbf{Benchmark} & \textbf{Method} & \textbf{Mean $T_1$} & \textbf{Pos.\ Steps} & \textbf{Mean $\Delta\mathcal{J}_{\mathcal{B}}$} \\
\midrule
\multirow{2}{*}{MedMCQA (0.6B)} & GRPO & $-0.0094$ & -- & $-0.0050$ \\
& \cellcolor[gray]{.93}IPD & \cellcolor[gray]{.93}$\mathbf{+0.1016}$ & \cellcolor[gray]{.93}-- & \cellcolor[gray]{.93}$\mathbf{+0.0138}$ \\
\midrule
\multirow{2}{*}{4B Multi-Bench} & GRPO & $+0.0022$ & 53.3\% & -- \\
& \cellcolor[gray]{.93}IPD & \cellcolor[gray]{.93}$\mathbf{+0.0060}$ & \cellcolor[gray]{.93}\textbf{72.2\%} & \cellcolor[gray]{.93}-- \\
\bottomrule
\end{tabular}%
\endgroup}
\caption{Three-seed first-order alignment $T_1$ and probe log-likelihood change $\Delta\mathcal{J}_{\mathcal{B}}$ on held-out probe $\mathcal{B}$ (GRPO $G=8$ vs.\ IPD $G \le 2$; \texttt{--}: not logged; per-step traces in Appendix Figure~\ref{fig:t1_medmcqa}).}
\label{tab:t1_summary}
\end{table}

Under a fixed prompt $S_0$, output-side RL must infer update directions from sparse binary rewards, whereas IPD uses $P_t$ to elicit verified teacher corrections directly. In Figure~\ref{fig:taylor}, IPD updates on only 15--30\% of queries per batch yet matches GRPO's batch accuracy through stronger, lower-variance gradients. Table~\ref{tab:t1_summary} confirms this across three seeds: on 0.6B MedMCQA, GRPO exhibits slightly negative alignment while IPD achieves strongly positive $T_1$ and a net likelihood gain (with $R_2 = -0.0878$ kept bounded by gradient clipping and the Base Anchor KL). Because $\mathcal{J}_{\mathcal{B}}$ measures continuous token likelihood rather than discrete accuracy flips, this positive $T_1$ directly explains why IPD lowers downstream SFT loss in Figure~\ref{fig:domain_loss}. On 4B unified adaptation, IPD similarly achieves 2.7$\times$ higher mean $T_1$ and a substantially larger share of positive steps (72.2\% vs.\ 53.3\%).

\section{Conclusion}
\label{sec:conclusion}

We presented Iterative-Prompt Distillation (IPD), an online self-distillation framework that internalizes evolving textual guidance into LoRA weights and deploys with only a 6-token default prompt. By running a frozen guided teacher only on mistakes ($G \le 2$) under a three-term KL loss, IPD eliminates test-time prompt overhead, matches GRPO in half the time, matches one-round GEPA distillation at 15.9$\times$ lower cost, and supports both shared playbooks and per-query feedback.

\FloatBarrier
\section*{Limitations}
First, our experiments focus on small-to-medium open-weight models (0.6B--4B), primarily within the Qwen family alongside Llama-3.2-3B-Instruct; scaling IPD to larger backbones (e.g., 7B--14B) and broader model families remains an important direction for future work. Second, IPD currently relies on programmatic verifiers or rule-based checkers to filter teacher corrections, so extending the framework to subjective, open-ended tasks will require replacing binary checkers with learned reward models or rubric-based judges. Finally, IPD is designed for low-budget online adaptation and gold-free verifiable settings; when abundant labeled training trajectories are already available offline, multi-epoch supervised fine-tuning remains a complementary alternative.

\section*{Ethics Statement}
All experiments use publicly available benchmarks (MedMCQA, Amazon Reviews, BIG-Bench, CrossNER, CoNLL-2003, BANKING77, InstructUIE, IFEval) and open-weight models in compliance with their respective licenses. Medical QA results on MedMCQA measure multiple-choice benchmark accuracy only and must not be used for clinical diagnosis or medical decision-making without rigorous domain verification and human oversight. External API usage is explicitly accounted for in Appendix Table~\ref{tab:api_cost} ($<$\$0.01 per three-domain IPD run), and all core mechanisms are additionally validated under zero-API local execution to support accessible, low-budget adaptation.

\bibliography{custom}

\clearpage
\appendix

\section{Hyperparameters, API Cost, and Implementation Details}
\label{app:hyper}

Table~\ref{tab:hyper} lists the shared training hyperparameters, Table~\ref{tab:gepa_overhead} measures test-time prompt lengths, and Table~\ref{tab:api_cost} summarizes external API usage. All runs execute serially on a single NVIDIA A800 (80GB) GPU with greedy decoding under $(S_0, U_0)$.

\paragraph{Implementation details.}
\textbf{(1) F1 binarization:} for CrossNER and InstructUIE-RE, online filtering sets $v = 1$ iff per-example micro-F1 $\ge 0.5$, while held-out evaluation reports dataset-level micro-F1.
\textbf{(2) Rule pruning:} each rule $r_k \in \mathcal{R}_t$ tracks batch counts $(c_k^+, c_k^-)$ (incrementing $c_k^+$ when $|\mathcal{V}_t| > 0$, else $c_k^-$ when $|\mathcal{W}_t| > |\mathcal{V}_t|$); rules with $c_k^- > c_k^+ + 3$ are pruned and $|\mathcal{R}_t|$ is capped at 6.
\textbf{(3) Adaptive trigger:} a low-fix streak increments when $|\mathcal{V}_t| < 2$ and triggers a checkpoint at streak 2 (after a 5-step cooldown).
\textbf{(4) Memory-efficient KL:} logits are sliced strictly over answer positions ($|y| + 1$ tokens) per verified trajectory with gradient accumulation.
\textbf{(5) Optimizer schema:} at each checkpoint, the optimizer reads active rules, hints, and up to two failures per task, returning JSON delta edits ($\le$30 words per rule, $\le$25 words per hint). In \textit{No-Gold IPD} and IFEval, gold labels are omitted.
\textbf{(6) Default prompts:} all methods deploy with $S_0 =$ ``You are a helpful assistant.'' (6 tokens) and \texttt{<answer>}\,\ldots\,\texttt{</answer>} templates.
\textbf{(7) Black-box baselines:} GEPA~\cite{agrawal2025gepa} runs up to 126 mutations per domain (33,058 total source evaluations), while MetaSPO~\cite{choi2025system} runs 3 bi-level iterations with $9 \times 3$ candidates.
\textbf{(8) IFEval variants:} \textit{IPD-Instance} and \textit{IPD-Hybrid} use $T = 30$, $b = 16$, $\text{lr} = 8 \times 10^{-6}$, and max new tokens 640 (train) / 1024 (eval). On $\mathcal{W}_t$, \textit{IPD-Instance} appends the student attempt (up to 500 chars) and failed constraint IDs to the teacher prompt; \textit{IPD-Hybrid} additionally runs dev-gated rule updates every 10 steps.

\begin{table}[t]
\centering
\resizebox{\columnwidth}{!}{%
\begingroup
\setlength{\tabcolsep}{4.0pt}
\fontsize{8.3}{9.8}\selectfont
\begin{tabular}{@{}lcccc@{}}
\toprule
\textbf{Domain} & \textbf{IPD $S_0$} & \textbf{GEPA Sys.} & \textbf{Ratio} & \textbf{GEPA Evals} \\
\midrule
Medical QA & 6 tok & 1,022 tok & $170\times$ & 15,272 \\
Review Analysis & 6 tok & 880 tok & $147\times$ & 8,837 \\
Reasoning & 6 tok & 661 tok & $110\times$ & 8,949 \\
\rowcolor[gray]{.93}
\textbf{Mean / Total} & \textbf{6 tok} & \textbf{854 tok} & \textbf{142$\times$} & \textbf{33,058} \\
\bottomrule
\end{tabular}%
\endgroup}
\caption{Test-time system prompt length (Qwen3-0.6B tokenizer) and GEPA source evaluations across three domains.}
\label{tab:gepa_overhead}
\end{table}

\begin{table}[t]
\centering
\resizebox{\columnwidth}{!}{%
\begingroup
\setlength{\tabcolsep}{4.2pt}
\fontsize{8.3}{9.8}\selectfont
\begin{tabular}{@{}lcccc@{}}
\toprule
\textbf{Method} & \textbf{Calls} & \textbf{Tokens} & \textbf{API Time} & \textbf{Est.\ Cost} \\
\midrule
IPD (Qwen3-8B, local) & 0 & 0 & 0.0m & \$0.00 \\
\rowcolor[gray]{.93}
IPD (DeepSeek, 0.6B) & 7.7 & 8.6K & 0.81m & $<$\$0.01 \\
\rowcolor[gray]{.93}
IPD (DeepSeek, 4B) & 11 & 12.2K & 1.11m & $<$\$0.01 \\
DS-RS-SFT ($1\times$) & 8 & 4.3K & 0.35m & $<$\$0.01 \\
DS-RS-SFT ($10\times$) & 80 & 48.8K & 4.71m & $\sim$\$0.02 \\
DS-RS-SFT ($75\times$) & 600 & 296.2K & 22.09m & $\sim$\$0.10 \\
\bottomrule
\end{tabular}%
\endgroup}
\caption{Three-domain external API call count, total tokens (prompt + completion), latency, and estimated USD cost (DeepSeek-v4-flash).}
\label{tab:api_cost}
\end{table}

\begin{table*}[t]
\centering
\resizebox{0.90\textwidth}{!}{%
\begingroup
\setlength{\tabcolsep}{7.0pt}
\renewcommand{\arraystretch}{0.92}
\fontsize{8.3}{9.6}\selectfont
\begin{tabular}{@{}lll@{}}
\toprule
\textbf{Category} & \textbf{Setting} & \textbf{Value} \\
\midrule
\multirow{3}{*}{Models \& Hardware}
& Hardware & Single NVIDIA A800 (80GB) GPU per run \\
& Backbones & Qwen3-0.6B-Base, Qwen3.5-4B, Meta Llama-3.2-3B-Instruct \\
& Prompt optimizers & Qwen3-8B (local), DeepSeek-v4-flash, GPT-6.1 \\
\midrule
\multirow{4}{*}{IPD Loop}
& LoRA & Rank $r_L = 16$, $\alpha = 32$, dropout $0$ (all attention \& MLP projections) \\
& Playbook capacity & $|\mathcal{R}_t| \le 6$ rules, 1 hint/task, $k = 2$ demos/task ($k = 6$ unified) \\
& Dev validation & 16-query $\mathcal{D}_{\mathrm{dev}} \subset \mathcal{D}$; triggered at $t = 1$, every 10 steps, or streak $\ge 2$ \\
& Rollouts per step & Student 1 ($T_{\text{temp}} = 1.0$) + teacher 1 greedy on $\mathcal{W}_t$ ($G \le 2$) \\
\midrule
\multirow{4}{*}{Optimization}
& Optimizer & AdamW, $\text{lr} = 5 \times 10^{-6}$ ($8 \times 10^{-6}$ on IFEval), grad clip $1.0$ \\
& Batch size $b$ & 16 queries per step (4 per source task) \\
& Distillation weights & Reverse KL $\lambda_{\mathrm{RKL}} = 0.25$, Base Anchor $\beta_{\mathrm{anc}} = 0.04$ \\
& Step budgets $T$ & 0.6B (s42/43/44): Med 40/30/20, Rev 20/20/20, Reas 20/10/20; 4B: 40/20/20 (unified 50, IFEval 30) \\
\midrule
\multirow{2}{*}{GRPO Baseline}
& Rollouts & $G = 8$ (and $G = 4$), $T_{\text{temp}} = 1.0$, binary verifier reward \\
& Policy update & Group-normalized advantage, $\beta_{\text{KL}} = 0.04$, clip ratio $\epsilon = 0.2$ \\
\bottomrule
\end{tabular}%
\endgroup}
\caption{Hardware environment and shared training hyperparameters.}
\label{tab:hyper}
\end{table*}

\section{Per-Seed Qwen3-0.6B and Control Runs}
\label{app:perseed}

Table~\ref{tab:perseed} lists individual seed results for all main-table methods on Qwen3-0.6B. Table~\ref{tab:perseed_fair} reports our offline rejection-sampling SFT, uniform 40/20/20 horizon, disjoint 32-query dev split (168 training queries), and No-Gold controls. For offline RS-SFT we report matched learning rate ($\text{lr}=5\times 10^{-6}$); under a tuned 3-epoch rate ($\text{lr}=5\times 10^{-5}$), DS-RS-SFT scores 47.01\% ($1\times$), 50.83\% ($10\times$), and 50.62\% ($75\times$, dropping Reasoning to 38.83\%), while local Qwen3-8B-RS-SFT reaches 51.73\%.

\begin{table*}[t]
\centering
\resizebox{0.86\textwidth}{!}{%
\begingroup
\setlength{\tabcolsep}{6.0pt}
\renewcommand{\arraystretch}{0.88}
\fontsize{8.1}{9.4}\selectfont
\begin{tabular}{@{}llccccc@{}}
\toprule
\textbf{Seed} & \textbf{Method} & \textbf{Medical} & \textbf{Review} & \textbf{Reasoning} & \textbf{Avg.} & \textbf{Time} \\
\midrule
\multirow{8}{*}{Seed 42}
& Default & 31.46 & 36.47 & 45.50 & 37.81 & -- \\
& MetaSPO & \textbf{33.96} & 36.47 & 44.42 & 38.28 & -- \\
& GEPA & 33.35 & \textbf{74.33} & 41.58 & 49.76 & -- \\
& GRPO ($G=8$) & 31.54 & 72.73 & 45.75 & 50.01 & 20.7m \\
& GRPO ($G=4$) & 31.42 & 73.67 & 46.00 & 50.36 & 16.7m \\
& \cellcolor[gray]{.93}IPD (Qwen3-8B) & \cellcolor[gray]{.93}31.91 & \cellcolor[gray]{.93}72.00 & \cellcolor[gray]{.93}45.83 & \cellcolor[gray]{.93}49.91 & \cellcolor[gray]{.93}12.2m \\
& \cellcolor[gray]{.93}IPD (DeepSeek) & \cellcolor[gray]{.93}33.38 & \cellcolor[gray]{.93}\textbf{74.33} & \cellcolor[gray]{.93}45.50 & \cellcolor[gray]{.93}51.07 & \cellcolor[gray]{.93}\textbf{9.0m} \\
& \cellcolor[gray]{.93}IPD (GPT-6.1) & \cellcolor[gray]{.93}32.73 & \cellcolor[gray]{.93}73.93 & \cellcolor[gray]{.93}\textbf{46.75} & \cellcolor[gray]{.93}\textbf{51.14} & \cellcolor[gray]{.93}12.2m \\
\midrule
\multirow{7}{*}{Seed 43}
& Default & 31.46 & 36.47 & 45.50 & 37.81 & -- \\
& MetaSPO & 33.20 & 57.00 & 43.58 & 44.59 & -- \\
& GEPA & 32.11 & 69.00 & 41.33 & 47.48 & -- \\
& GRPO ($G=8$) & \textbf{33.34} & 74.20 & 45.58 & \textbf{51.04} & 14.3m \\
& \cellcolor[gray]{.93}IPD (Qwen3-8B) & \cellcolor[gray]{.93}33.06 & \cellcolor[gray]{.93}63.13 & \cellcolor[gray]{.93}46.17 & \cellcolor[gray]{.93}47.45 & \cellcolor[gray]{.93}8.6m \\
& \cellcolor[gray]{.93}IPD (DeepSeek) & \cellcolor[gray]{.93}31.28 & \cellcolor[gray]{.93}\textbf{74.47} & \cellcolor[gray]{.93}46.00 & \cellcolor[gray]{.93}50.58 & \cellcolor[gray]{.93}\textbf{6.3m} \\
& \cellcolor[gray]{.93}IPD (GPT-6.1) & \cellcolor[gray]{.93}31.46 & \cellcolor[gray]{.93}71.93 & \cellcolor[gray]{.93}\textbf{46.33} & \cellcolor[gray]{.93}49.91 & \cellcolor[gray]{.93}7.6m \\
\midrule
\multirow{7}{*}{Seed 44}
& Default & 31.46 & 36.40 & 45.50 & 37.79 & -- \\
& MetaSPO & 31.56 & 36.47 & 39.17 & 35.73 & -- \\
& GEPA & 31.45 & 70.27 & 40.25 & 47.32 & -- \\
& GRPO ($G=8$) & 31.93 & 72.93 & 46.00 & 50.29 & 19.3m \\
& \cellcolor[gray]{.93}IPD (Qwen3-8B) & \cellcolor[gray]{.93}\textbf{33.11} & \cellcolor[gray]{.93}72.40 & \cellcolor[gray]{.93}\textbf{46.42} & \cellcolor[gray]{.93}\textbf{50.64} & \cellcolor[gray]{.93}10.6m \\
& \cellcolor[gray]{.93}IPD (DeepSeek) & \cellcolor[gray]{.93}32.55 & \cellcolor[gray]{.93}\textbf{73.60} & \cellcolor[gray]{.93}45.58 & \cellcolor[gray]{.93}50.58 & \cellcolor[gray]{.93}10.2m \\
& \cellcolor[gray]{.93}IPD (GPT-6.1) & \cellcolor[gray]{.93}30.16 & \cellcolor[gray]{.93}72.47 & \cellcolor[gray]{.93}45.83 & \cellcolor[gray]{.93}49.49 & \cellcolor[gray]{.93}\textbf{8.5m} \\
\midrule
\multirow{7}{*}{Mean}
& Default & 31.46 & 36.44 & 45.50 & 37.80 & -- \\
& MetaSPO & \textbf{32.91} & 43.31 & 42.39 & 39.54 & $\sim$79.8m \\
& GEPA & 32.30 & 71.20 & 41.06 & 48.19 & $\sim$117.6m \\
& GRPO ($G=8$) & 32.27 & 73.29 & 45.78 & 50.45 & 18.1m \\
& \cellcolor[gray]{.93}IPD (Qwen3-8B) & \cellcolor[gray]{.93}32.69 & \cellcolor[gray]{.93}69.18 & \cellcolor[gray]{.93}46.14 & \cellcolor[gray]{.93}49.33 & \cellcolor[gray]{.93}10.5m \\
& \cellcolor[gray]{.93}IPD (DeepSeek) & \cellcolor[gray]{.93}32.40 & \cellcolor[gray]{.93}\textbf{74.13} & \cellcolor[gray]{.93}45.69 & \cellcolor[gray]{.93}\textbf{50.74} & \cellcolor[gray]{.93}\textbf{8.5m} \\
& \cellcolor[gray]{.93}IPD (GPT-6.1) & \cellcolor[gray]{.93}31.45 & \cellcolor[gray]{.93}72.78 & \cellcolor[gray]{.93}\textbf{46.30} & \cellcolor[gray]{.93}50.18 & \cellcolor[gray]{.93}9.4m \\
\bottomrule
\end{tabular}%
\endgroup}
\caption{Per-seed and mean held-out accuracy (\%) on Qwen3-0.6B with total three-domain training time.}
\label{tab:perseed}
\end{table*}

\begin{table*}[t]
\centering
\resizebox{0.88\textwidth}{!}{%
\begingroup
\setlength{\tabcolsep}{5.5pt}
\fontsize{8.2}{9.6}\selectfont
\begin{tabular}{@{}lcccccc@{}}
\toprule
\textbf{Method} & \textbf{Seed 42} & \textbf{Seed 43} & \textbf{Seed 44} & \textbf{Mean} & \textbf{API Calls} & \textbf{Time} \\
\midrule
\multicolumn{7}{@{}l}{\textit{Offline Rejection-Sampling SFT Controls}} \\
DS-RS-SFT ($1\times$) & 49.81 & 49.84 & 50.76 & 50.14\stds{0.55} & 8 & 0.9m \\
DS-RS-SFT ($10\times$) & 52.23 & 51.54 & 50.46 & 51.41\stds{0.89} & 80 & 7.3m \\
DS-RS-SFT ($75\times$) & 51.34 & -- & -- & 51.34 & 600 & 25.4m \\
Qwen3-8B-RS-SFT (tuned) & 52.56 & 50.97 & 51.65 & 51.73\stds{0.80} & 0 & 3.1m \\
\midrule
\multicolumn{7}{@{}l}{\textit{Uniform Horizon (40/20/20), Disjoint Dev (32q), and No-Gold Controls}} \\
GEPA-Distill & 51.17 & 50.50 & 50.12 & 50.60\stds{0.53} & 0 & 134.8m \\
GRPO (uniform) & 50.01 & 50.91 & 50.22 & 50.38\stds{0.47} & 0 & 24.4m \\
IPD (Qwen3-8B, uniform) & 49.91 & 47.07 & 50.41 & 49.13\stds{1.80} & 0 & 12.6m \\
IPD (Disjoint Dev) & 49.79 & 46.20 & 49.25 & 48.41\stds{1.94} & $\sim$9 & 10.0m \\
\rowcolor[gray]{.93}
IPD (Disjoint + No-Gold) & \textbf{49.98} & -- & -- & 49.98 & 9 & 11.2m \\
\bottomrule
\end{tabular}%
\endgroup}
\caption{Per-seed control experiments on Qwen3-0.6B (three-domain macro-average \%). GEPA-Distill takes 117.6m search + 17.2m distillation.}
\label{tab:perseed_fair}
\end{table*}

\section{Downstream Supervised Fine-Tuning and Retention}
\label{app:sft}

\begin{figure}[t]
    \centering
    \includegraphics[width=\columnwidth]{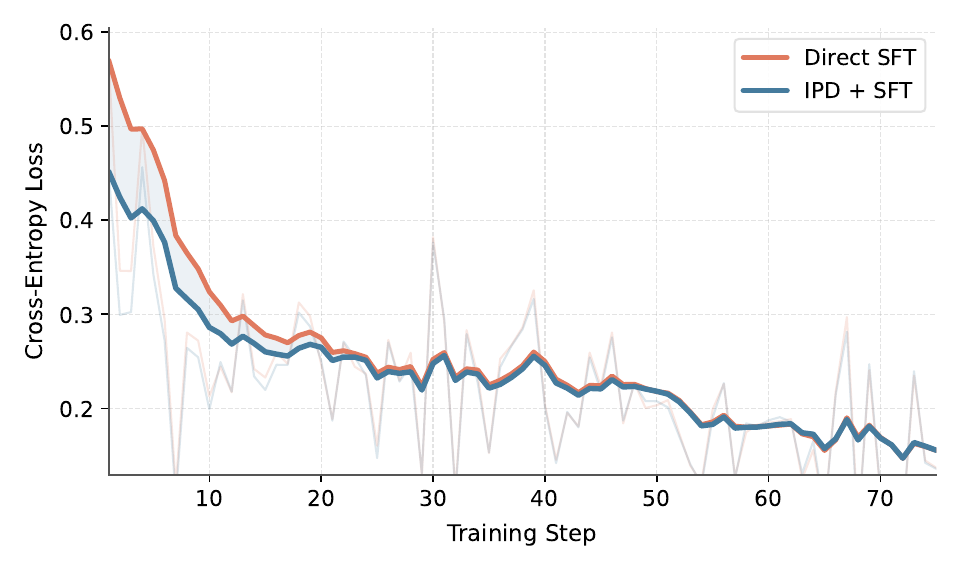}
    \caption{1-epoch supervised LoRA cross-entropy loss (EMA-smoothed) on the unified Qwen3.5-4B three-benchmark suite.}
    \label{fig:multibench_loss}
\end{figure}

Table~\ref{tab:sft_loss} reports post-adaptation SFT accuracy and cross-entropy loss on Qwen3-0.6B (complementing Figure~\ref{fig:domain_loss}; a paired dropout $0.05$ check gives nearly identical 50.77\% / CE 0.3303) and Qwen3.5-4B (1--3 epochs, Figure~\ref{fig:multibench_loss}).

\begin{table*}[t]
\centering
\resizebox{0.92\textwidth}{!}{%
\begingroup
\setlength{\tabcolsep}{5.5pt}
\fontsize{8.3}{9.8}\selectfont
\begin{tabular}{@{}lccccc@{}}
\toprule
\textbf{Method} & \textbf{Task 1} & \textbf{Task 2} & \textbf{Task 3} & \textbf{Avg.\ (\%)} & \textbf{Mean CE} \\
\midrule
\multicolumn{6}{@{}l}{\textit{Qwen3-0.6B (Medical / Review / Reasoning)}} \\
Direct SFT (20 steps) & 31.11\stds{0.52} & 74.02\stds{0.30} & 45.78\stds{0.35} & 50.30\stds{0.17} & 0.3795 \\
GRPO + SFT (20 steps) & 31.91\stds{0.80} & 75.09\stds{0.73} & 45.75\stds{0.17} & 50.92\stds{0.50} & 0.3363 \\
\rowcolor[gray]{.93}
IPD + SFT (20 steps, s42) & 30.60 & 75.60 & 46.08 & 50.76 & \textbf{0.3313} \\
Direct SFT (40 steps) & 31.27 & 75.89 & 47.53 & 51.56 & -- \\
Direct SFT (60 steps) & 31.22 & 76.53 & 48.50 & 52.08 & -- \\
\midrule
\multicolumn{6}{@{}l}{\textit{Qwen3.5-4B Unified Multi-Bench (CrossNER / BANKING77 / InstructUIE-RE)}} \\
Direct SFT (1 epoch) & 56.47 & 76.40 & 28.37 & 53.75\stds{2.18} & 0.2282 \\
\rowcolor[gray]{.93}
IPD + SFT (1 epoch) & 57.05 & 76.73 & 29.71 & 54.50\stds{1.44} & \textbf{0.2201} \\
Direct SFT (2 epochs) & 59.8 & 79.2 & 33.2 & 57.41\stds{0.97} & 0.111 \\
IPD + SFT (2 epochs) & 59.8 & 78.7 & 32.2 & 56.90\stds{1.31} & 0.111 \\
Direct SFT (3 epochs) & 62.2 & 78.7 & 34.0 & 58.27\stds{0.62} & 0.050 \\
IPD + SFT (3 epochs) & 61.0 & 77.5 & 34.2 & 57.58\stds{0.34} & 0.049 \\
\bottomrule
\end{tabular}%
\endgroup}
\caption{Post-adaptation supervised LoRA fine-tuning on Qwen3-0.6B (local Qwen3-8B IPD) and Qwen3.5-4B. Untouched BIG-Bench retention stays at 91.50--91.92\% vs.\ 91.58\% Default.}
\label{tab:sft_loss}
\end{table*}

\section{Cadence, CrossNER, and IFEval Ablations}
\label{app:ablation}

\begin{figure*}[t]
    \centering
    \includegraphics[width=0.90\textwidth]{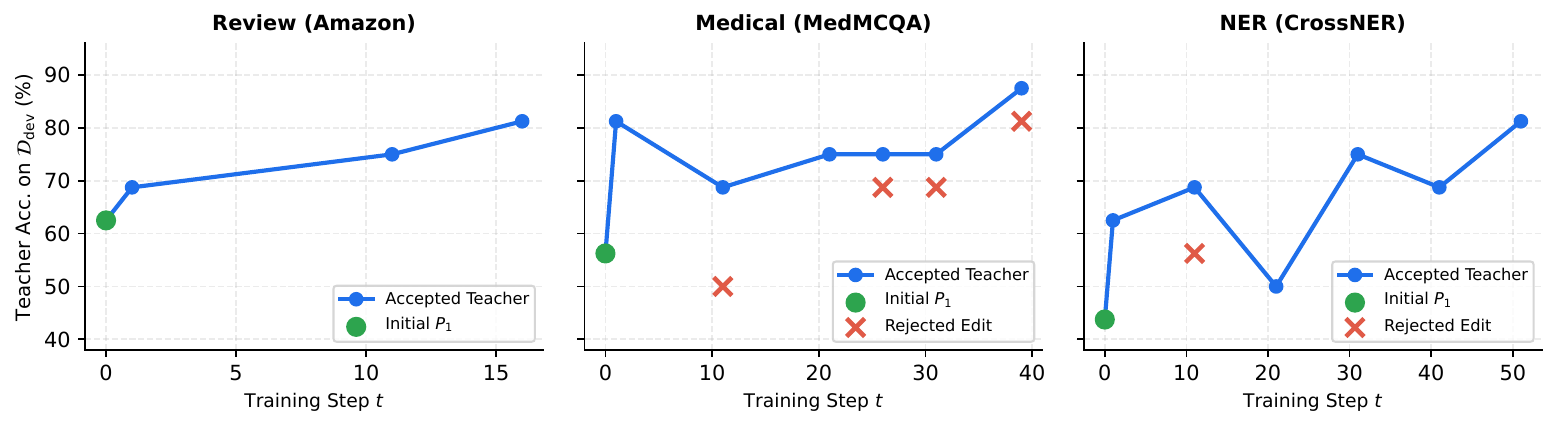}
    \caption{Guided teacher validation accuracy on $\mathcal{D}_{\mathrm{dev}}$ across iterative prompt-revision rounds (Qwen3.5-4B, DeepSeek-v4-flash). Accepted updates raise teacher headroom while Dev-gate filters out noisy candidate edits ($\times$).}
    \label{fig:dev_evo}
\end{figure*}

Figure~\ref{fig:dev_evo} tracks guided teacher accuracy on $\mathcal{D}_{\mathrm{dev}}$ across checkpoints (between checkpoints, FIFO refreshes of $\mathcal{E}_t$ can cause brief dips). On seed 43 without Dev-gate, a corrupted step-1 edit drops dev accuracy from 37.5\% to 12.5\% and lowers Review from 63.13\% to 52.93\%.

\begin{figure*}[t]
    \centering
    \includegraphics[width=0.68\textwidth]{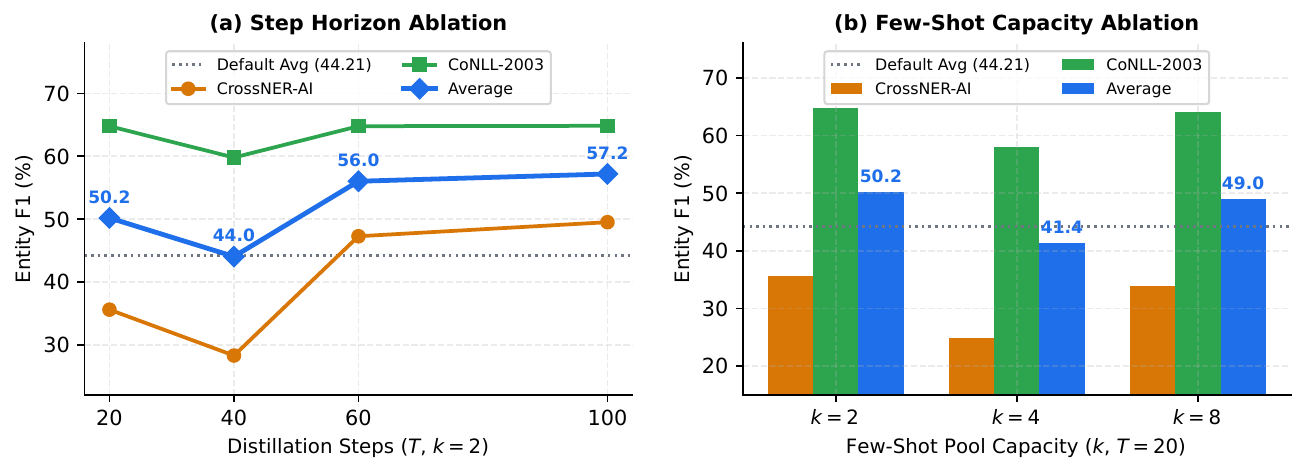}
    \caption{CrossNER ablations on distillation steps $T$ and few-shot capacity $k$ (Qwen3.5-4B; entity F1 \%).}
    \label{fig:ablation}
\end{figure*}

Figure~\ref{fig:ablation} and Table~\ref{tab:crossner_controls} show CrossNER step-horizon ($T$), few-shot capacity ($k$), and hindsight oracle sweeps on Qwen3.5-4B. In the zero-API 3-seed CrossNER runs (Table~\ref{tab:ablation_crossner}), \textit{IPD (self-optimized)} wins CrossNER-AI on all three seeds (41.02 / 38.54 / 38.54 vs.\ 36.68 / 35.34 / 35.05 for \textit{SDPO-like}).

Table~\ref{tab:cadence_ablation} ablates update cadence on MedMCQA ($T=20$), and Table~\ref{tab:timing_breakdown} breaks down training time (83.7--86.0\% in distillation). Table~\ref{tab:ifeval_perseed} reports full per-seed IFEval results; cluster bootstrap ($N=541$, 10k resamples) confirms \textit{IPD-Instance} outperforms Default ($+2.59\%$, $p=0.012$ prompt; $+2.32\%$, $p=0.0004$ inst.) and GRPO ($+0.88\%$, $p=0.042$ inst.).

\begin{table}[t]
\centering
\resizebox{\columnwidth}{!}{%
\begingroup
\setlength{\tabcolsep}{4.4pt}
\fontsize{8.2}{9.7}\selectfont
\begin{tabular}{@{}lcccc@{}}
\toprule
\textbf{Setting} & \textbf{AI} & \textbf{CoNLL} & \textbf{Avg.} & \textbf{$\Delta$} \\
\midrule
Default & 28.77 & 59.64 & 44.21 & -- \\
\midrule
IPD ($T=20,\; k=2$) & 35.58 & 64.80 & 50.19 & $+5.98$ \\
IPD ($T=40,\; k=2$) & 28.27 & 59.81 & 44.04 & $-0.17$ \\
\rowcolor[gray]{.93}
IPD ($T=60,\; k=2$) & 47.27 & 64.80 & 56.03 & $+11.82$ \\
\rowcolor[gray]{.93}
IPD ($T=100,\; k=2$) & \textbf{49.51} & \textbf{64.86} & \textbf{57.19} & $\mathbf{+12.98}$ \\
Oracle (hindsight, $T=60$) & \textit{53.21} & \textit{63.83} & \textit{58.52} & \textit{$+$14.31} \\
\midrule
IPD ($T=20,\; k=4$) & 24.80 & 58.01 & 41.40 & $-2.81$ \\
IPD ($T=20,\; k=8$) & 33.87 & 64.08 & 48.98 & $+4.77$ \\
\bottomrule
\end{tabular}%
\endgroup}
\caption{Step-horizon ($T$), few-shot capacity ($k$), and hindsight oracle sweeps on CrossNER (Qwen3.5-4B, seed 42, entity F1 \%), matching Figure~\ref{fig:ablation}.}
\label{tab:crossner_controls}
\end{table}

\begin{table}[t]
\centering
\resizebox{\columnwidth}{!}{%
\begingroup
\setlength{\tabcolsep}{3.4pt}
\fontsize{8.2}{9.6}\selectfont
\begin{tabular}{@{}lcccccc@{}}
\toprule
\textbf{Cadence} & \textbf{Acc./Rej.} & \textbf{Prompt} & \textbf{Gate} & \textbf{Distill} & \textbf{Total} & \textbf{Acc.} \\
\midrule
Default & -- & -- & -- & -- & -- & 50.60 \\
\midrule
\rowcolor[gray]{.93}
Every 10 steps & 1 / 1 & \textbf{2.11m} & \textbf{0.96m} & \textbf{19.49m} & \textbf{22.56m} & \textbf{49.26} \\
Every 5 steps & 2 / 2 & 5.24m & 2.10m & 22.79m & 30.13m & 48.33 \\
Every 1 step & 12 / 8 & 24.65m & 10.04m & 21.28m & 55.97m & 49.10 \\
\bottomrule
\end{tabular}%
\endgroup}
\caption{Prompt-evolution cadence ablation on MedMCQA (Qwen3.5-4B, fixed $T=20$, seed 42, held-out \%). Short $T=20$ isolates update overhead; full $T=40$ reaches 59.28\% in Table~\ref{tab:main_4b}.}
\label{tab:cadence_ablation}
\end{table}

\begin{table}[t]
\centering
\resizebox{\columnwidth}{!}{%
\begingroup
\setlength{\tabcolsep}{4.2pt}
\fontsize{8.2}{9.7}\selectfont
\begin{tabular}{@{}lccccc@{}}
\toprule
\textbf{Model} & \textbf{API} & \textbf{Gate} & \textbf{Warm} & \textbf{Distill} & \textbf{Total} \\
\midrule
Qwen3-0.6B & 0.79m & 0.51m & 0.16m & 7.52m (84\%) & 8.99m \\
Qwen3.5-4B & 1.11m & 3.48m & 2.10m & 41.06m (86\%) & 47.75m \\
\bottomrule
\end{tabular}%
\endgroup}
\caption{Three-domain wall-clock training time breakdown for IPD (DeepSeek, seed 42).}
\label{tab:timing_breakdown}
\end{table}

\begin{table*}[t]
\centering
\resizebox{0.92\textwidth}{!}{%
\begingroup
\setlength{\tabcolsep}{5.2pt}
\fontsize{8.2}{9.6}\selectfont
\begin{tabular}{@{}lcccccc@{}}
\toprule
\textbf{Method} & \textbf{Seed 42 (P / I)} & \textbf{Seed 43 (P / I)} & \textbf{Seed 44 (P / I)} & \textbf{Prompt (\%)} & \textbf{Inst.\ (\%)} & \textbf{Time} \\
\midrule
\multicolumn{7}{@{}l}{\textit{Qwen3.5-4B (541 Prompts / 834 Constraints)}} \\
Default & 80.22 / 85.37 & -- & -- & 80.22 & 85.37 & -- \\
\textit{Ref: Qwen3.5-9B} & \textit{82.99 / 87.65} & -- & -- & \textit{82.99} & \textit{87.65} & -- \\
IPD-Playbook & 80.96 / 86.57 & -- & -- & 80.96 & 86.57 & 15.9m \\
Vanilla SDPO & 81.70 / 86.45 & 80.78 / 85.97 & 82.26 / 87.41 & 81.58\stds{0.75} & 86.61\stds{0.73} & \textbf{8.1m} \\
Matched SDPO & 82.26 / 87.53 & 81.52 / 86.69 & 80.59 / 86.09 & 81.45\stds{0.83} & 86.77\stds{0.72} & 22.1m \\
GRPO & 82.44 / 87.17 & \textbf{82.26} / 86.93 & 80.78 / 86.33 & 81.82\stds{0.91} & 86.81\stds{0.43} & 41.6m \\
\rowcolor[gray]{.93}
IPD-Instance & \textbf{83.73} / \textbf{88.25} & 81.70 / \textbf{87.05} & \textbf{82.99} / \textbf{87.77} & \textbf{82.81}\stds{1.03} & \textbf{87.69}\stds{0.60} & 15.0m \\
\hspace{0.5em}w/o Base Anchor & 80.04 / 85.73 & -- & -- & 80.04 & 85.73 & 14.8m \\
\hspace{0.5em}w/o Reverse KL & 82.44 / 87.05 & -- & -- & 82.44 & 87.05 & 16.0m \\
IPD-Hybrid & 83.18 / 87.41 & -- & -- & 83.18 & 87.41 & 18.1m \\
\midrule
\multicolumn{7}{@{}l}{\textit{Meta Llama-3.2-3B-Instruct}} \\
Default & 71.53 / 79.38 & -- & -- & 71.53 & 79.38 & -- \\
Vanilla SDPO & 70.61 / 79.50 & 69.87 / 78.90 & 68.95 / 77.70 & 69.81\stds{0.83} & 78.70\stds{0.92} & \textbf{10.0m} \\
\rowcolor[gray]{.93}
IPD-Instance & \textbf{70.98} / \textbf{79.26} & \textbf{71.90} / \textbf{79.74} & \textbf{70.43} / \textbf{78.42} & \textbf{71.10}\stds{0.75} & \textbf{79.14}\stds{0.67} & 20.4m \\
\bottomrule
\end{tabular}%
\endgroup}
\caption{Per-seed gold-free IFEval results under one unified official checker (Prompt-Strict / Instruction-Strict \%; best adapted method in \textbf{bold}). \textit{IPD-Hybrid} rejects all global edits ($|\mathcal{R}_T|=0$).}
\label{tab:ifeval_perseed}
\end{table*}

\section{Dataset Statistics and Evaluation Protocol}
\label{app:datasets}

Table~\ref{tab:datasets} summarizes training and held-out splits across all seven benchmarks. CoNLL-2003 serves only as the second evaluation target within CrossNER. For IFEval, we synthesize 240 zero-leakage multi-constraint prompts across 30 topics by composing 2--3 non-conflicting constraints sampled from official IFEval verifier families~\cite{zhou2023ifeval}, programmatically verifying zero string overlap with all 541 official test prompts.

\begin{table*}[t]
\centering
\resizebox{\textwidth}{!}{%
\begingroup
\setlength{\tabcolsep}{6.0pt}
\small
\begin{tabular}{@{}llllc@{}}
\toprule
\textbf{Benchmark / Domain} & \textbf{Train / Source Split} & \textbf{Held-Out Test Split} & \textbf{Eval Size} & \textbf{Metric} \\
\midrule
Medical QA (MedMCQA) & OB/GYN, Medicine, Pharmacology, Pathology ($4 \times 50$) & Anatomy, Pediatrics, Dental, Surgery & 234 / 234 / 500 / 369 & Accuracy \\
Review Analysis (Amazon) & Beauty, Game, Baby, Office ($4 \times 50$) & Electronics, Pet, Sports & 500 / 500 / 500 & Accuracy \\
Reasoning (BIG-Bench) & Logic Grids, Shuffled Obj., Deduction, Temporal ($4 \times 50$) & Object Counting, Colored Obj., Epistemic & 200 / 400 / 400 & Accuracy \\
\midrule
CrossNER (Entity Extraction) & Politics, Science, Music, Literature ($4 \times 50$) & AI, CoNLL-2003 & 500 / 500 & Entity F1 \\
BANKING77 (Intent) & 77-class banking queries (200 train) & Held-out banking queries & 500 & Accuracy \\
InstructUIE-RE (Relation) & Structured relation extraction (200 train) & Held-out relation extraction & 500 & Micro-F1 \\
\midrule
IFEval (Gold-Free Verifier) & 240 zero-leakage synthetic multi-constraint prompts & Official IFEval (25 verifiers) & 541 / 834 & Prompt / Inst.\ Acc. \\
\bottomrule
\end{tabular}%
\endgroup}
\caption{Training/source and held-out evaluation splits across all seven benchmarks.}
\label{tab:datasets}
\end{table*}

\section{First-Order Update Alignment (\texorpdfstring{$T_1$}{T1}) Measurements}
\label{app:taylor}

\begin{figure}[!htb]
    \centering
    \includegraphics[width=0.90\columnwidth]{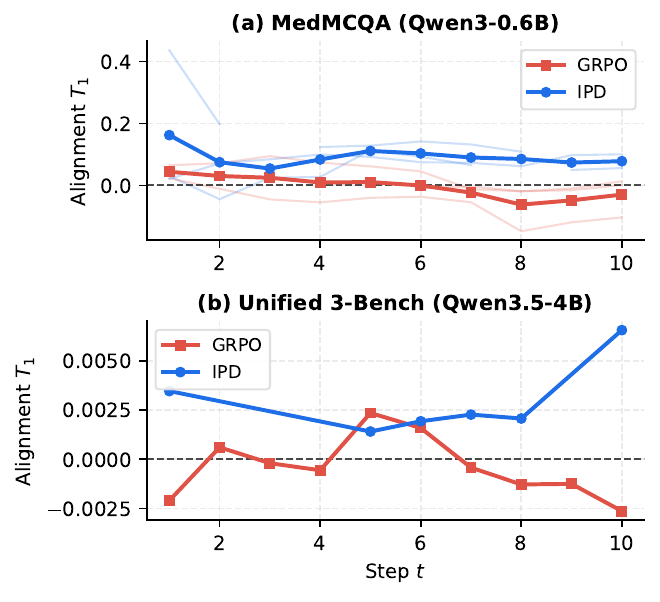}
    \caption{Per-step first-order alignment $T_1$ on held-out probe $\mathcal{B}$ for IPD vs.\ GRPO. \textbf{(a)} Qwen3-0.6B MedMCQA (3 seeds; bold mean, faint seeds). \textbf{(b)} Qwen3.5-4B unified adaptation (steps 1--10, seed 42; 3-seed means in Table~\ref{tab:t1_summary}).}
    \label{fig:t1_medmcqa}
\end{figure}

To verify update alignment under Eq.~\eqref{eq:taylor}, we snapshot LoRA parameters before and after each AdamW step and compute exact $T_1 = \langle \nabla_\theta \mathcal{J}_{\mathcal{B}}(\theta_t), \Delta\theta_t \rangle$ on the identical held-out gold probe $\mathcal{B}$ for IPD and GRPO. Figure~\ref{fig:t1_medmcqa} plots per-step alignment traces complementing Table~\ref{tab:t1_summary}.

\section{Evolved Guidance Prompts Across Iterations}
\label{app:guidance}

\begin{figure*}[t]
    \centering
    \includegraphics[width=0.68\textwidth]{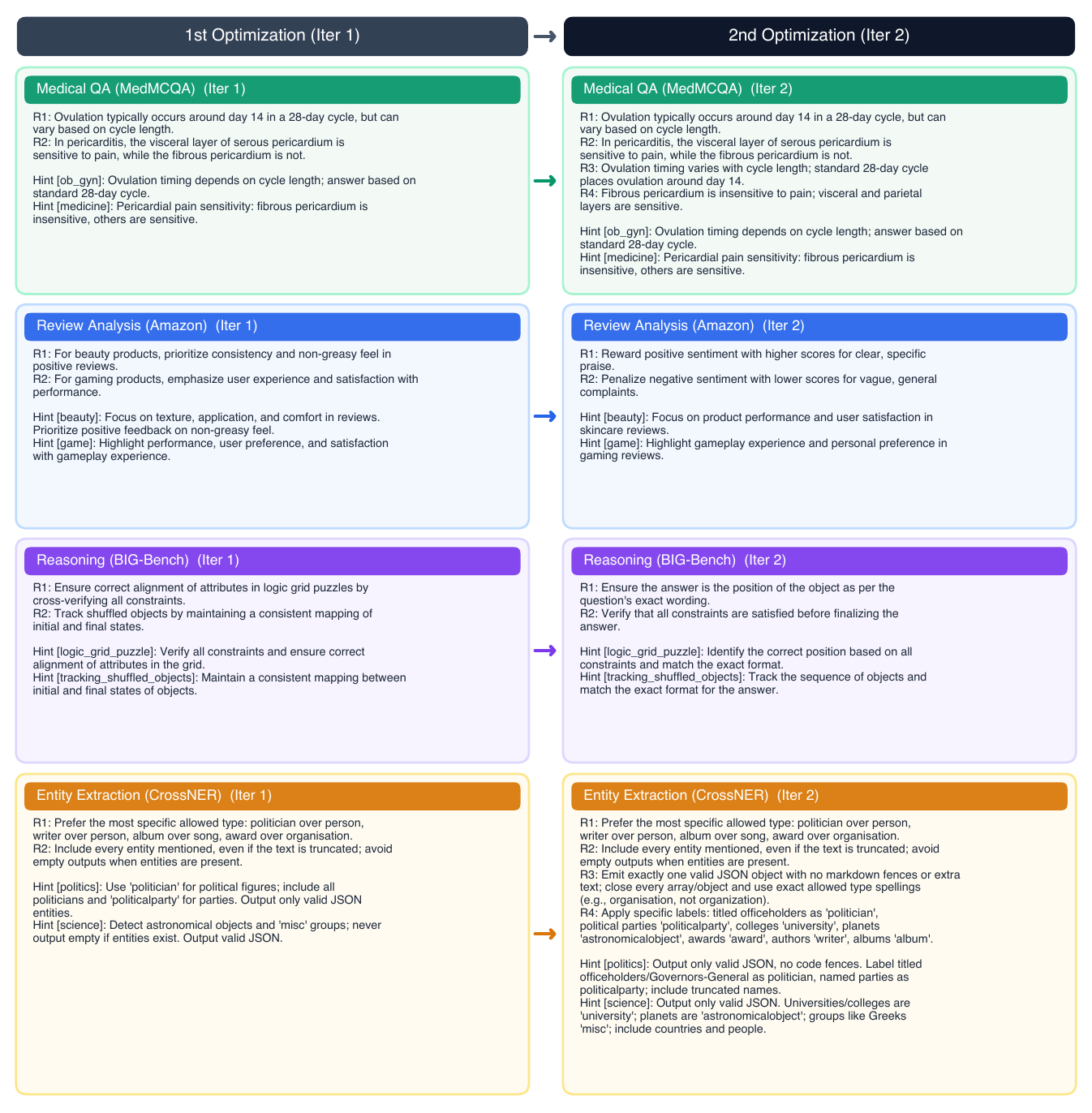}
    \caption{First and second optimization rounds of guidance $P_t$ across Medical QA, Review Analysis, Reasoning, and CrossNER.}
    \label{fig:prompts_all}
\end{figure*}

Figure~\ref{fig:prompts_all} compares Rounds 1--2 of evolved guidance across Medical QA, Review Analysis, Reasoning, and CrossNER (all discarded before deployment). Review Analysis and CrossNER evolve transferable formatting and decision rules, whereas limited factual headroom on 0.6B Medical QA yields narrower fact-specific rules ($+0.94\%$ 3-seed gain on 0.6B vs.\ $+8.68\%$ on 4B).

\end{document}